\pdfoutput=1
\documentclass{article}

\PassOptionsToPackage{table}{xcolor}  %
\usepackage{iclr2027_conference,times}
\iclrfinalcopy

\usepackage{graphicx}
\usepackage{float}
\usepackage{booktabs}
\usepackage{longtable}
\usepackage{amsmath}
\usepackage{amssymb}
\usepackage{subcaption}
\usepackage{xspace}
\usepackage{url}
\usepackage{hyperref,enumitem,wrapfig}
\usepackage{makecell}
\usepackage{xcolor}
\usepackage{algorithm}
\usepackage{algpseudocode}

\definecolor{calibdependent}{RGB}{237,244,252}
\definecolor{budgetinsensitive}{RGB}{253,242,228}

\usepackage{eccvabbrv}

\newcommand{\LSE}{\operatorname{LSE}}
\newcommand{\unit}{\operatorname{unit}}
\newcommand{\ours}{\textit{ONE}}

\title{One Score for All: Robust OOD Detection across Pretrained Classifiers}

\author{Jin Mo Yang$^{1}$, Wooseok Lee$^{1}$, Hyung-Sin Kim$^{1}$, Saewoong Bahk$^{2}$ \\
$^{1}$Seoul National University \quad $^{2}$Electronics and Telecommunications Research Institute (ETRI) \\
\texttt{\{jmyang,andylws,hyungkim\}@snu.ac.kr}, \texttt{sbahk@etri.re.kr}
}

\begin{document}

\maketitle

\begin{abstract}
\label{sec:abstract}
Post-hoc out-of-distribution (OOD) detection should remain useful across pretrained classifiers and calibration budgets. In practice, however, changes in the pretrained model can reverse the in-distribution (ID)/OOD ordering of feature statistics, while class-relative references can become unreliable when estimated from few samples. 
We propose \ours, a common scoring and fitting procedure that uses pretrained class information both to combine detection evidence and to estimate its reference. Raw logits and Gaussian-form fit in normalized feature space are combined within corresponding classes before pooling. The resulting score retains each branch's overall evidence together with their soft class overlap, rather than discarding class correspondence through scalar fusion.
We estimate the feature reference by shrinking empirical class centers toward classifier-derived priors according to sample counts and estimated mismatch, while regularizing covariance according to sample availability. The reference and separate evidence scales are fitted using labeled ID data, with the network frozen.
We evaluate each score by its regret, the AUROC gap to the best of the 25 evaluated scores on each setting or checkpoint. On nine benchmark settings and 30 public ImageNet checkpoints, \ours~has the smallest maximum regret (4.4 and 6.7 points) and the smallest mean regret, and its mean AUROC is also the highest (86.9 and 85.6). Its mean regret is the smallest at every balanced calibration budget, from one labeled ID sample per class to full calibration. Code is available at \url{https://github.com/JinMoYang/ONE-OOD}.

\end{abstract}

\section{Introduction}\label{sec:intro}

Post-hoc out-of-distribution (OOD) detection aims to equip an existing classifier with a rejection rule without retraining the network~\citep{hendrycks2016baseline,liu2020energy}.
In practice, however, changing the pretrained classifier can change which OOD scoring method works best. A method that performs well on one model may fail on another, while selecting a replacement method using OOD validation data requires representative OOD examples and makes the choice depend on that validation set. 
We instead investigate a common scoring and fitting procedure that uses only the classifier's features and linear head, together with labeled in-distribution (ID) data, across architectures, training recipes, and calibration budgets. These settings are critical for the deployment of OOD detectors. A post-hoc detector is attached to a classifier whose architecture and training recipe are not known when the detector is designed. The OOD data it will encounter are unknown as well. In addition, when users collect labeled ID images to calibrate the detector, the number of images needed for each class becomes a practical burden. Deployment therefore calls for one score for all: a single post-hoc score that stays close to the best available score on whatever classifier it is attached to, even with few labeled images per class.

\begin{figure}[t]
    \centering
    \vspace{-3ex}
    \includegraphics[width=\linewidth]{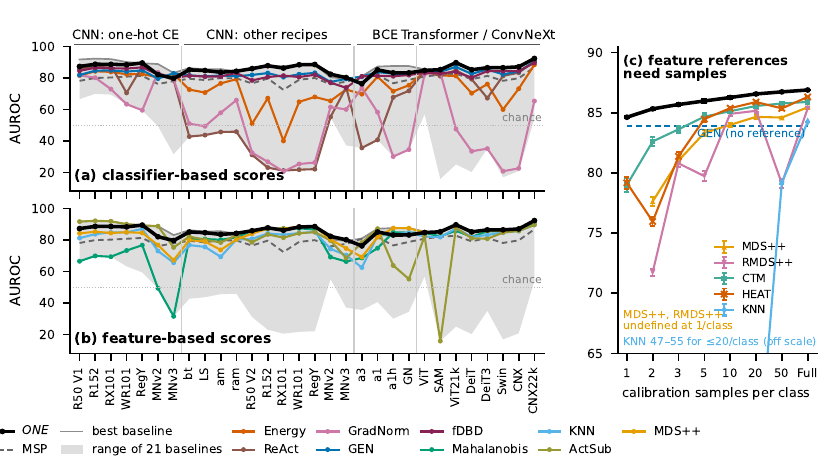}
    \vspace{-4.5ex}
    \caption{%
    \textbf{OOD detection performance depends on the pretrained model and calibration budget.} 
    (a, b) AUROC averaged over eight OOD datasets on 30 public ImageNet checkpoints; the gray band spans 21 baselines (Table~\ref{tab:benchmark} has all 24). (c) Nine-setting mean AUROC per balanced per-class budget; error bars: standard deviation over four draws.
    }
    \label{fig:teaser}
\end{figure}

Two forms of dependence complicate this goal.
\textbf{Model dependence} concerns both detection performance and the interpretation of the underlying statistics. 
The relative performance of OOD scores \textit{varies across pretrained classifiers} (Figure~\ref{fig:teaser}a,b), and even a simple statistic can reverse its ID/OOD ordering: in our fixed-architecture ImageNet comparison, larger feature norms favor ID inputs for the plain cross-entropy model but OOD inputs for its label-smoothed counterpart (Figure~\ref{fig:evidence}). 
\textbf{Sample dependence} arises because class-relative feature methods rely on references estimated from labeled ID data, such as stored features, class centers, or covariance statistics. With few calibration examples, these references can become unreliable, and the resulting detection performance depends on \textit{how many ID examples} are available for estimation (Figure~\ref{fig:teaser}c).

To address these two forms of dependence, we propose \ours, a scoring and fitting procedure built from two class-indexed measurements.
\textbf{Classifier support} is the raw logit for a candidate class. \textbf{Class-relative feature fit} measures how closely the normalized feature matches that class's estimated reference, using within-class variation to define the distance. 
Their relative detection performance changes across checkpoints and OOD sets (Figure~\ref{fig:supportfit}). We use the classifier both to supply input-specific responses and to inform the estimation of class locations.

The first distinction is \textit{where evidence is combined}. Two sources can each produce a strong scalar score while favoring different classes. We therefore combine the classifier's logit and Gaussian-form feature fit within each candidate class before pooling. An exact decomposition separates the resulting score into the two branches' overall evidence and a soft class-overlap term. This retains class correspondence that scalar fusion discards, while log-sum-exp aggregation preserves alternatives to the top prediction.

The second distinction is \textit{how the reference is estimated}. We treat classifier weight directions as informative but imperfect priors for class centers and shrink empirical means toward them. Class counts determine the available sample evidence, while estimated classifier–sample mismatch determines a shared prior strength. Covariance shrinkage separately regulates the distance metric when samples are scarce. Both evidence scales are fitted separately using ID labels, with no network updates or OOD-dependent weight search. 
The same scoring form and fitting rules are fixed across models, while class references and evidence scales are fitted separately for each model.

With full ID calibration, \ours{} has the smallest maximum and mean regret across nine benchmark settings (4.4 and 1.8) and 30 public ImageNet checkpoints (6.7 and 1.6), with the highest mean AUROC on both (86.9 and 85.6). Its mean regret remains the smallest at every balanced calibration budget, down to one sample per class. On three larger models, CLIP ViT-L/14, SigLIP SO400M, and EVA02-L, it stays within 0.6 AUROC of the best score. Matched controls separate the contribution of class correspondence from that of the fitted branches.

Our contributions are: (1) an analysis of model and sample dependence in OOD evidence; (2) \ours, a class-aligned score with classifier-informed reference estimation and ID-only scale fitting; and (3) cross-model and calibration-budget evaluations with matched combination controls.

\section{Related Work}\label{sec:related}

We focus on post-hoc OOD detection with frozen classifiers, using their features and linear head together with labeled ID calibration data.

\vspace{0.5ex}\noindent\textbf{Variation across Pretrained Models.} Large-scale evaluations report that OOD detection performance varies with the architecture and training recipe of the classifier~\citep{galil2023framework,kim2024investigation,xiong2025diagnosing}, and across training strategies for one architecture no post-hoc score is best throughout~\citep{krumpl2026one}. \citet{xiong2025diagnosing} recover performance by fine-tuning the final layer or retraining with a revised recipe. Recently, Mahalanobis++~\citep{muller2025mahalanobis} traced the variation of Mahalanobis detection to differences in feature norm and removed it by normalizing features. Model dependence, however, extends beyond one statistic: whether classifier support or class-relative feature fit is more informative changes with the model and the OOD data (Figure~\ref{fig:supportfit}a). Rather than correcting one of these measurements, \ours{} retains both and combines them within each class; it addresses sample dependence by estimating class references from classifier-derived priors and the available ID samples. We organize the remaining methods around the two measurements, \textit{classifier support} and \textit{class-relative feature fit}, and how they are estimated and combined.

\vspace{0.5ex}\noindent\textbf{Classifier Evidence.}
MSP, GEN, and TRIM summarize normalized class probabilities~\citep{hendrycks2016baseline,liu2023gen,kim2024investigation}, while MaxLogit, Energy, and LogitGap use unnormalized logits~\citep{basart2022scaling,liu2020energy,liang2026revisiting}. GradNorm uses gradients from divergence to a uniform output distribution~\citep{huang2021importance}. ReAct, ASH, SCALE, and DICE modify activations or classifier weights~\citep{sun2021react,djurisic2023ash,xu2024scale,sun2024dice}. \ours's classifier branch retains the full original logit vector so that each response can be combined with feature fit to the corresponding class.

\vspace{0.5ex}\noindent\textbf{Feature References.}
Feature references differ in what they keep from the ID data. KNN is non-parametric and keeps the ID features themselves~\citep{sun2022out}. The others are parametric. CTM and SHE keep one mean per class and score by cosine similarity or dot product~\citep{ngoc2023cosine,zhang2023she}. The Mahalanobis family adds a shared covariance: Mahalanobis detection fits class centers and covariance on raw features~\citep{lee2018mahalanobis}, relative Mahalanobis subtracts a class-agnostic reference~\citep{ren2021simple}, Mahalanobis++ normalizes features before fitting~\citep{muller2025mahalanobis}, and GEM pools the class Gaussians with log-sum-exp~\citep{morteza2022provable}. fDBD uses classifier decision-boundary geometry, while NCI uses classifier-weight geometry as detection evidence~\citep{pmlr-v235-liu24ax,liu2025detecting}.
\ours~uses classifier directions as imperfect priors, balancing them against empirical means according to sample counts and estimated mismatch while separately regularizing covariance.

\begin{table}[t]
    \centering\footnotesize
    \setlength{\tabcolsep}{2.5pt}
    \caption{\textbf{Evidence-combination methods.} Class correspondence: whether, and how, the combination checks that the classifier evidence and the feature evidence favor the same class.
    }
    \vspace{-2ex}
    \label{tab:combination}
    \begin{tabular}{lllll}
        \toprule
        & \multicolumn{2}{c}{Ingredients} & \multicolumn{2}{c}{Combination} \\
        \cmidrule(lr){2-3}\cmidrule(lr){4-5}
        Method & Classifier evidence & Feature evidence & Class correspondence & Rule \\
        \midrule
        ViM & energy & residual norm & none & difference \\
        NNGuide & energy & kNN similarity & none & product \\
        ActSub & subspace energy & subspace cosine & none & product \\
        HEAT & energy & class Gaussians & none & standardized sum \\
        MME & SCALE, ViM, fDBD & PCA, nearest mean & top-1 agreement, fixed factor & product \\
        COMBOOD & none & kNN, Mahalanobis & none & sum \\
        \midrule
        \textbf{\ours} & per-class logits & per-class Gaussian fit & soft overlap, all classes & sum per class, LSE \\
        \bottomrule
    \end{tabular}
\end{table}

\vspace{0.5ex}\noindent\textbf{Evidence Combination.} 
In Table~\ref{tab:combination}, ViM, NNGuide, COMBOOD, ActSub, and HEAT  combine complementary detection signals through different constructions~\citep{wang2022vim,park2023nnguide,rajasekaran2024combood,zongur2025actsub,lafon2023heat}. MME provides a close precedent for class correspondence through a hard classifier–nearest-mean consistency factor~\citep{rakotoarivony2025mme}.
The distinction of \ours~is its \textit{specific combination} of class-aligned scoring and classifier-informed reference estimation. 
The score preserves soft class correspondence alongside the overall evidence of both branches, while the reference estimator adjusts reliance on pretrained class geometry according to the available ID observations.

\section{Model and Sample Dependence of OOD Evidence}\label{sec:evidence}

We examine two questions that guide our construction: (1) how the interpretation of detection evidence changes across pretrained models, and (2) how reliably a class reference can be estimated from limited ID data.
Each reported AUROC averages eight OOD datasets (Appendix~\ref{app:protocol}).
When a statistic is treated as an ID score, AUROC above 50 indicates that larger values favor ID inputs, whereas AUROC below 50 indicates the opposite.

\subsection{Detection Signals Change with the Pretrained Model}\label{sec:modeldependence}

\begin{figure}[t]
    \centering
    \includegraphics[width=\linewidth]{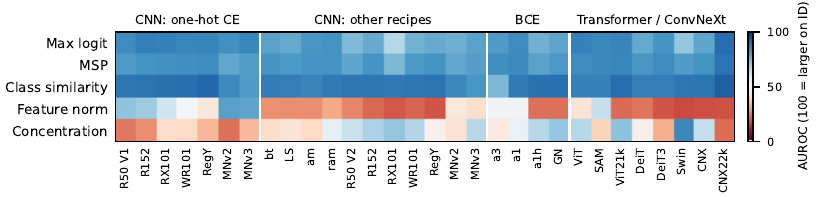}\\[4pt]
    \includegraphics[width=\linewidth]{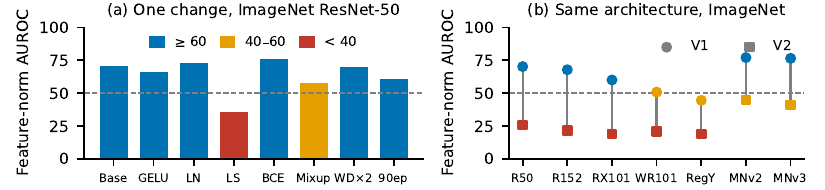}
    \vspace{-4.5ex}
    \caption{
    \textbf{Feature statistics can change their ID/OOD ordering across models.} \textbf{Top:} AUROC of five statistics (Appendix~\ref{app:protocol}) on the 30 public ImageNet checkpoints; above 50 (blue), larger values favor ID inputs. \textbf{Bottom:} feature-norm AUROC (a) for a ResNet-50 and seven variants that each change one training factor, and (b) for seven V1/V2 pairs of the same architecture.
    }
    \label{fig:evidence}
\end{figure}

Across 30 public ImageNet checkpoints spanning training recipes and architectures, 
Figure~\ref{fig:evidence} compares five measurements: maximum logit, maximum softmax probability, feature norm, activation concentration, and maximum cosine similarity to ID class centers.
Maximum logit and class similarity exceed 60 AUROC on all 30 public ImageNet checkpoints.
Feature norm does so on only five and falls below 40 on 17; activation concentration also changes direction across the panel.
Model dependence therefore concerns more than the relative performance of scoring methods: a statistic interpreted as ID evidence for one model can favor OOD inputs for another.

Opposite orderings also occur when one ResNet-50 training or architectural factor changes: feature-norm AUROC is 70.5 for the baseline and 35.8 with label smoothing, and Mixup weakens it to 57.6 (Figure~\ref{fig:evidence}a). 
All seven public V1/V2 checkpoint pairs likewise exhibit lower feature-norm AUROC in V2, five of them below 40 (Figure~\ref{fig:evidence}b). 
Appendix~\ref{app:protocol} specifies all training recipes.

\subsection{Feature References Depend on the Available ID Samples}\label{sec:sampledependence}

A class-relative reference must itself be estimated. Figure~\ref{fig:teaser}c varies the number of labeled calibration examples per class across nine settings while keeping the networks fixed. Reducing the budget from full calibration to two samples per class lowers MDS++ mean AUROC from 85.5 to 77.6, and at one sample per class its pooled covariance is undefined, whereas classifier-only GEN, which requires no estimated reference, remains at 83.9. Thus, the usefulness of feature-based evidence depends not only on the representation but also on the available ID observations.
Because the classifier already encodes class-specific information, we use it to supplement the available ID observations when estimating normalized class references.
Section 4 specifies how these references are estimated and combined with the classifier’s responses while retaining class correspondence.

\section{\ours: Class-Aligned Scoring with Classifier-Informed References}\label{sec:method}

A frozen classifier produces features $z\in\mathbb R^D$ and logits $\ell(z)=Wz+\beta\in\mathbb{R}^C$, where $\boldsymbol{\beta}$ denotes the classifier bias. Given access to these quantities and labeled ID calibration data $\mathcal{D}=\{(z_i,y_i)\}_{i=1}^{N}$, \ours{} estimates class centers, a shared distance metric, and two evidence scales without updating the network. 
Following Mahalanobis++~\citep{muller2025mahalanobis}, we use normalized features $x=z/\|z\|_2$ for feature fit while retaining the original logits for classifier support (Figure~\ref{fig:normalization}, Appendix~\ref{app:additional}). 
Fitting occurs once per model and calibration budget; larger detection scores indicate ID.

\vspace{0.5ex}\textbf{Overview.} \ours{} scores an input by $S(z)=\LSE_c\bigl(\kappa_l\ell_c(z)-\kappa_m d_c^2(x)\bigr)$: for each class, the classifier's logit is penalized by the distance of $x$ to that class's center before pooling over classes (Section~\ref{sec:fusion}). The centers $\widetilde\mu_c$ blend each class's sample mean with a prior derived from the classifier weights, relying on the prior when a class has few samples (Section~\ref{sec:estimation}); the distance uses a shared covariance shrunk toward an isotropic one when samples are few (Section~\ref{sec:covariance}); and the scales $\kappa_l,\kappa_m$ are fitted on the ID calibration data (Section~\ref{sec:calibration}). Algorithm~\ref{alg:one} in Appendix~\ref{app:estimator} lists the steps.

\subsection{Combine Corresponding Classes Before Pooling}\label{sec:fusion}

\begin{figure}[t]
    \centering
    \includegraphics[width=\linewidth]{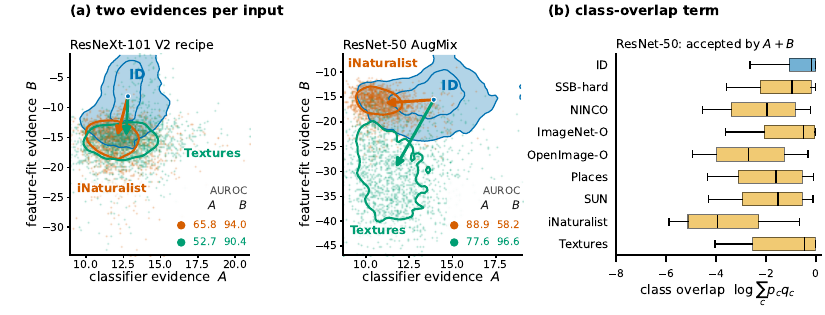}
    \vspace{-4ex}
    \caption{
    \textbf{Complementary branch evidence and class overlap beyond scalar fusion.}
    (a) Classifier evidence $A$ versus feature-fit evidence $B$ at full ID calibration: ID density (blue, 50\% and 90\%), each OOD set's points and 50\% region, and arrows between medians; insets give each branch's AUROC. (b) Class overlap among inputs that $A+B$ accepts at 95\% TPR (boxes 25--75\%, whiskers 10--90\%). Appendix~\ref{app:combination} shows four checkpoints.}
    \label{fig:supportfit}
\end{figure}

We retain classifier support and feature fit for each candidate class until the final aggregation. Let $\widetilde{\mu}_c$ denote the estimated center of class $c$, and let $P_\lambda$ be the precision matrix obtained from the regularized shared covariance $\widehat{\Sigma}_\lambda$. For the normalized feature $x$, define
\begin{equation}
    d_c^2(x)=(x-\widetilde{\mu}_c)^\top P_\lambda (x-\widetilde{\mu}_c),\qquad
    a_c(z)=\kappa_l\ell_c(z),\qquad
    b_c(x)=-\kappa_m d_c^2(x),
    \label{eq:evidence}
\end{equation}
where $\kappa_l,\kappa_m>0$ are scales fitted separately using ID labels. The classifier term $a_c$ measures support for class $c$, while the feature term $b_c$ increases as the input approaches that class's reference under the fitted metric. The reference and scale-fitting procedures are specified in Sections 4.2–4.4.

We combine these measurements within each class before pooling:
\begin{equation}
    \boxed{S(z)=\LSE_{c}\bigl(a_c(z)+b_c(x)\bigr),}\qquad
    \LSE_{c}(u_c)=\log\sum_{c=1}^{C}e^{u_c}.
    \label{eq:score}
\end{equation}
The shared class index pairs each classifier response with the feature fit to the corresponding class reference. Log-sum-exp aggregation retains alternative classes rather than restricting feature fit to the classifier's top prediction. The quadratic feature term has Gaussian log-likelihood form, up to an input- and class-independent normalizer when the covariance is nonsingular. Both terms nevertheless derive from the same representation: the construction does not assume independent observations or identify $S$ with a calibrated probability of being ID.

\vspace{0.5ex}\textbf{Why retain both sources?} Pooling the branches separately gives their overall evidence: $A=\LSE_{c}(a_c)$ and $B=\LSE_{c}(b_c)$.
Figure~\ref{fig:supportfit}a shows that their relative usefulness depends on both the model and the OOD set. 
Feature fit is stronger for both iNaturalist and Textures on ResNeXt-101 V2. On ResNet-50 AugMix, however, classifier evidence $A$ is stronger for iNaturalist (88.9 versus 58.2 AUROC), while feature fit $B$ is stronger for Textures (96.6 versus 77.6). Thus, even for a fixed model, neither branch is uniformly preferable across the illustrated OOD sets. We therefore retain both measurements and examine what information their combination should preserve.

\vspace{0.5ex}\textbf{What scalar fusion discards: class correspondence.}
Two branches can produce strong overall evidence while favoring different classes. Adding only their scalar scores, $A+B$, cannot recover that distinction. Let $p=\operatorname{softmax}(a)$ and $q=\operatorname{softmax}(b)$ denote the branches' normalized class responses. Eq. (2) decomposes exactly as
\begin{equation}
    S=\underbrace{A}_{\text{classifier evidence}}+\underbrace{B}_{\text{feature-fit evidence}}+\underbrace{\log\sum_c p_cq_c}_{\text{class overlap}}.
    \label{eq:overlap}
\end{equation}
Scalar fusion $A+B$ retains each branch’s overall evidence but discards their correspondence across classes. Eq. (3) restores this information through soft class overlap. Equivalently, $e^{A+B}$ includes all classifier–feature class pairs, whereas $e^S$ includes only matching indices. The overlap depends on concentration as well as correspondence: identical uniform responses have overlap $1/C$. Figure~\ref{fig:supportfit}b examines information remaining among scalar-accepted inputs; Section 5.2 evaluates the complete scores with both fitted branches held fixed.

\vspace{0.5ex}\textbf{Raw logits retain the classifier level.} 
Our classifier branch uses the full logit vector rather than reducing it to scalar MaxLogit.
Since $a_c=\log p_c+A$, the score satisfies
\begin{equation}
    S(z)=A(z)+\log\sum_c p_c(z)\,e^{b_c(x)}.
    \label{eq:level}
\end{equation}
Probability weighting preserves class correspondence but removes the input-dependent classifier level $A$; scalar fusion instead removes the overlap term. We retain both quantities and evaluate their contributions through the matched controls in Section 5.2.

\subsection{Estimate Class Centers from Classifier Priors and ID Samples}\label{sec:estimation}

We estimate each class center in three steps. First, we compute empirical statistics from the available ID features. Second, we place classifier-derived class directions in the same feature space to obtain prior centers. Third, we blend the empirical and prior centers according to class counts and an estimated shared prior strength.

\vspace{0.5ex}\textbf{Empirical statistics.}
Let $\hat y_i=\arg\max_c\ell_c(z_i)$, $\mathcal I_c=\{i:y_i=\hat y_i=c\}$, $n_c=|\mathcal I_c|$, and $C_+=\{c:n_c>0\}$. 
For observed classes, $\bar x_c=n_c^{-1}\sum_{i\in\mathcal I_c}x_i$, while $\mu_G=N^{-1}\sum_i x_i$ uses all calibration examples. Thus, $n_c$ counts correctly classified examples rather than the nominal budget (Appendix~\ref{app:protocol} reports how many examples and classes this excludes). The empirical covariance $\widehat\Sigma_0$ is computed around these class means before shrinkage.
Class-specific statistics describe correctly classified ID examples; the nominal budget is measured before this filtering.

\vspace{0.5ex}\textbf{Classifier-derived priors.} 
Centered classifier rows provide class-specific directions, with $\unit(v)=v/\|v\|_2$:
\begin{equation}
    \bar{w}=\frac{1}{C}\sum_{c=1}^{C}w_c,\qquad
    \widehat{w}_c=\unit(w_c-\bar{w}),\qquad
    m_c^W=\mu_G+\alpha\widehat{w}_c.
    \label{eq:prior}
\end{equation}
Centering removes the classifier-row component shared across classes before normalization. We place the resulting directions in feature space using $\mu_G$ as an offset and a shared coefficient $\alpha$, fitted by minimizing $\sum_{c\in C_+}\|\bar x_c-\mu_G-\alpha\widehat w_c\|_2^2$. 
The resulting $m_c^W$ is an imperfect prior, which we combine with the empirical mean rather than use unconditionally.

\vspace{0.5ex}\textbf{Balancing prior and sample information.} 
For an observed class, the final center is
\begin{equation}
    \widetilde{\mu}_c=\unit\!\left[\rho_c\bar{x}_c+(1-\rho_c)m_c^W\right],\qquad
    \rho_c=\frac{n_c}{n_c+n_0}.
    \label{eq:center}
\end{equation}
For an unobserved class, we use $\widetilde\mu_c=\operatorname{unit}(m_c^W)$. Eq.~\eqref{eq:center} is the unit-vector minimizer of a weighted squared-distance objective balancing proximity to the empirical mean and the classifier-derived prior. Thus, $n_0$ acts as a shared pseudo-count. For fixed $n_0$, classes with fewer observations rely more on the prior, while well-sampled classes rely more on their empirical means. We blend the mean vectors before normalizing; only the final center is constrained to unit norm.

We set the shared pseudo-count $n_0$ by comparing two quantities: the variability of ID features within classes and the remaining mismatch between empirical and classifier-derived centers.
\begin{equation}
    \widehat{\tau}^{\,2}=\frac{1}{|C_+|}\sum_{c\in C_+}\left[\|\bar{x}_c-m_c^W\|_2^2-\frac{\operatorname{tr}(\widehat{\Sigma}_{0})}{n_c}\right],\qquad
    n_0=\max\left\{\frac{\operatorname{tr}(\widehat{\Sigma}_{0})}{\max(\widehat{\tau}^{\,2},\epsilon)},\epsilon\right\},\quad \epsilon=10^{-6}.
    \label{eq:prior_strength}
\end{equation}
The ratio balances within-class variation against noise-adjusted classifier–sample mismatch. Greater remaining mismatch reduces prior reliance. As the prior offset and coefficient are fitted on the same observations, the correction is a plug-in approximation, not an exactly unbiased estimate.

\subsection{Regularize the Distance Metric According to Sample Availability}\label{sec:covariance}

Center estimation determines where each class is represented; covariance estimation determines how deviations from that location are weighted.
Using the correctly classified calibration examples defined above, let $\nu=\sum_{c\in C_+}n_c-|C_+|$.
When $\nu>0$, the empirical pooled covariance is
\begin{equation}
    \widehat{\Sigma}=\frac{1}{\nu}\sum_{c\in C_+}\sum_{i\in\mathcal{I}_c}(x_i-\widetilde{\mu}_c)(x_i-\widetilde{\mu}_c)^\top.
    \label{eq:pooled}
\end{equation}
When no within-class degrees of freedom remain, we use the total scatter of the correctly classified examples instead (Appendix~\ref{app:estimator}). The trace in Equation~\eqref{eq:prior_strength} uses the scatter $\widehat\Sigma_0$ around the class means $\bar x_c$, which does not depend on the centers.
Regularization uses $n_{\mathrm{eff}}=\max(\nu,1)$.

We shrink the empirical covariance toward an isotropic reference:
\begin{equation}
    \widehat{\Sigma}_\lambda=(1-\lambda)\widehat{\Sigma}+\lambda tI,\qquad
    t=\frac{\operatorname{tr}(\widehat{\Sigma})}{D},\qquad
    \lambda=\frac{D}{D+n_{\mathrm{eff}}}.
    \label{eq:covariance}
\end{equation}
We use the symmetric pseudoinverse $P_\lambda=\widehat\Sigma_\lambda^\dagger$ as the precision matrix. 
Smaller effective counts increase shrinkage toward an isotropic metric. For unit features and centers, that endpoint reduces to cosine-based fit up to a common scale and offset. Center shrinkage determines class location; covariance shrinkage regulates how deviations are weighted.

\subsection{Fit Evidence Scales Using ID Labels}\label{sec:calibration}

After estimating the reference, we fit one positive scale for each branch.
Let $E_{ic}^{(l)}=\ell_c(z_i)$ and $E_{ic}^{(m)}=-d_c^2(x_i)$.
For either branch $j\in\{l,m\}$, we minimize ID classification cross-entropy:
\begin{equation}
    \min_{\kappa_j>0}\ \frac{1}{|\mathcal{T}|}\sum_{i\in\mathcal{T}}\left[\LSE_c\!\left(\kappa_jE_{ic}^{(j)}\right)-\kappa_jE_{iy_i}^{(j)}\right],
    \label{eq:kappa}
\end{equation}
where $\mathcal{T}$ is the calibration set.
Both scales use all available ID calibration examples, including incorrectly classified ones, and are fitted separately with the fixed numerical procedure in Appendix~\ref{app:estimator}. We then sum the scaled potentials without an additional mixture coefficient. Class-label fitting does not determine calibrated ID probabilities: an input-dependent shift shared across classes leaves class probabilities unchanged while shifting the detection score. Separate fitting is a fixed design choice, not a resolution of this ambiguity.

\section{Experiments}\label{sec:experiments}

\textbf{Evaluation Settings.} 
We evaluate benchmark OOD performance and robustness across pretrained models.
The benchmark comprises \textit{nine settings} on public checkpoints spanning CNN, transformer, and ConvNeXt families: 
ResNet-18 on CIFAR-10 and CIFAR-100; WideResNet-40-2 (WRN) on CIFAR-100; and ResNet-50, ViT-B, Swin-B, ConvNeXt-B, DeiT-B, and EfficientNet-B0 on ImageNet.
Each setting averages \textit{eight OOD datasets}, including both near- and far-OOD shifts, following the dataset organization of OpenOOD v1.5~\citep{yang2022openood,zhang2023openood}; checkpoint sources are listed in Appendix~\ref{app:protocol}. 
The 30-checkpoint ImageNet panel tests robustness across architectures and training recipes within one ID dataset; eight controlled ResNet-50 models vary one training or architectural factor at a time under the same protocol.
All comparisons use frozen models and cached features and logits; head access is specified in Appendix~\ref{app:protocol}, estimator details in Appendix~\ref{app:estimator}, and per-OOD results in Appendix~\ref{app:perood}.

\begin{table}[t]
    \centering\scriptsize\setlength{\tabcolsep}{2.0pt}
    \caption{\textbf{9 benchmark settings and 30 public ImageNet models, full ID calibration.} AUROC averaged over eight OOD datasets, with regret (the gap to the best listed score on each setting or model). CNX: ConvNeXt-B; EffB0: EfficientNet-B0. Right: recipe groups of Figure~\ref{fig:teaser} (CE: torchvision V1 CNNs with one-hot CE; Other: their V2 versions and four ResNet-50 recipes; BCE: four ResNet-50s with binary CE; Trf.: transformers and ConvNeXt). $^\dagger$Needs multi-layer features; $^\ddagger$trains energy networks.
    }
    \vspace{-2ex}
    \resizebox{\linewidth}{!}{
    \begin{tabular}{lrrrrrrrrrrrr|rrrrrrr}
\toprule
& \multicolumn{12}{c|}{9 benchmark settings} & \multicolumn{7}{c}{30 ImageNet models} \\
\cmidrule(lr){2-13}\cmidrule(lr){14-20}
& \multicolumn{10}{c}{AUROC} & \multicolumn{2}{c|}{Regret} & \multicolumn{5}{c}{AUROC} & \multicolumn{2}{c}{Regret} \\
\cmidrule(lr){2-11}\cmidrule(lr){12-13}\cmidrule(lr){14-18}\cmidrule(lr){19-20}
Score & \makecell[c]{R18 \\ (C10)} & \makecell[c]{R18 \\ (C100)} & WRN & R50 & ViT & Swin & CNX & DeiT & EffB0 & Mean & Mean & Max & CE & Other & BCE & Trf. & All & Mean & Max \\
\midrule
MSP & 90.3 & 78.2 & 74.3 & 78.2 & 82.8 & 85.0 & 79.8 & 79.2 & 79.6 & 80.8 & 7.9 & 13.6 & 79.3 & 78.1 & 79.5 & 81.4 & 79.4 & 7.7 & 15.0 \\
GEN & 91.2 & 80.3 & 77.4 & 81.9 & 87.0 & 88.3 & 84.1 & 82.6 & 82.1 & 83.9 & 4.8 & 9.9 & 83.3 & 81.2 & \textbf{82.4} & 85.0 & 82.8 & 4.3 & 9.9 \\
TRIM & 90.2 & 80.2 & 77.8 & 80.3 & 85.9 & 87.0 & 85.5 & 84.1 & 81.1 & 83.6 & 5.2 & 11.5 & 81.8 & 81.2 & \textbf{82.4} & 85.1 & 82.5 & 4.6 & 11.5 \\
MaxLogit & 90.9 & 80.2 & 77.2 & 81.6 & 82.9 & 85.3 & 76.3 & 75.4 & 77.7 & 80.8 & 7.9 & 11.5 & 82.6 & 74.8 & 77.6 & 79.8 & 78.3 & 8.8 & 23.2 \\
Energy & 91.0 & 80.3 & 77.1 & 81.5 & 81.3 & 84.1 & 73.2 & 70.3 & 74.2 & 79.2 & 9.5 & 15.2 & 82.5 & 66.2 & 74.3 & 76.8 & 73.9 & 13.2 & 47.4 \\
LogitGap & 89.8 & 80.1 & 77.8 & 81.8 & 85.6 & 87.0 & 81.8 & 80.5 & 80.9 & 82.8 & 5.9 & 10.0 & 83.2 & 79.0 & 80.7 & 83.4 & 81.4 & 5.8 & 13.8 \\
GradNorm & 61.3 & 70.3 & 50.3 & 81.7 & 47.5 & 39.7 & 22.6 & 33.4 & 56.0 & 51.4 & 37.3 & 65.3 & 74.3 & 43.4 & 49.1 & 48.8 & 52.8 & 34.3 & 66.9 \\
ReAct & 91.0 & 80.3 & 75.9 & 85.8 & 85.0 & 89.5 & 83.4 & 79.2 & 80.2 & 83.4 & 5.4 & 9.0 & 82.9 & 38.8 & 53.9 & 81.5 & 62.5 & 24.6 & 66.8 \\
DICE & 85.4 & 79.8 & 70.4 & 83.1 & 63.3 & 71.0 & 55.7 & 59.8 & 44.6 & 68.1 & 20.6 & 40.3 & 80.7 & 43.4 & 64.6 & 62.4 & 60.0 & 27.1 & 63.2 \\
ASH-S & 23.5 & 64.6 & 51.9 & 89.0 & 25.1 & 45.5 & 20.8 & 20.3 & 50.8 & 43.5 & 45.2 & 71.6 & 86.7 & 62.7 & 79.7 & 34.0 & 62.9 & 24.2 & 69.6 \\
SCALE & 34.0 & 61.0 & 51.7 & 89.6 & 48.5 & 85.2 & 48.5 & 66.8 & 53.8 & 59.9 & 28.8 & 61.1 & 87.0 & 63.6 & 77.3 & 65.5 & 71.4 & 15.7 & 60.1 \\
KNN & 92.3 & 81.5 & 80.8 & 81.3 & 87.4 & 87.6 & 85.8 & 82.1 & 79.4 & 84.2 & 4.5 & 10.5 & 80.1 & 78.6 & 78.4 & 84.7 & 80.6 & 6.6 & 18.5 \\
SHE & 86.1 & 78.4 & 60.9 & 83.0 & \textbf{90.0} & 82.2 & 76.2 & 83.0 & 70.2 & 78.9 & 9.8 & 24.0 & 77.3 & 67.1 & 71.4 & 78.4 & 73.0 & 14.1 & 33.0 \\
MDS & 86.3 & 66.4 & 77.0 & 66.6 & 86.0 & 88.2 & 86.5 & 82.1 & 77.6 & 79.6 & 9.1 & 25.2 & 62.4 & 81.2 & 78.3 & 85.5 & 77.6 & 9.5 & 51.7 \\
MDS++ & 91.8 & 81.1 & \underline{81.0} & 84.3 & 89.2 & 89.9 & 86.9 & 84.9 & 80.0 & 85.5 & 3.3 & 7.5 & 81.1 & \underline{82.2} & 81.6 & \underline{86.9} & 83.1 & 4.0 & 16.0 \\
RMDS++ & 92.1 & 81.1 & 80.8 & 82.5 & 88.6 & 88.9 & 86.7 & \textbf{85.5} & 82.1 & 85.4 & 3.4 & 9.3 & 82.5 & 81.6 & \underline{82.3} & \underline{86.9} & 83.3 & 3.8 & 10.9 \\
fDBD & 90.4 & 80.8 & 80.9 & 84.5 & 83.9 & 88.4 & 84.4 & 80.2 & 81.2 & 83.9 & 4.9 & 7.2 & 84.6 & 80.0 & 81.3 & 84.1 & 82.4 & 4.8 & \underline{7.9} \\
NCI & 90.7 & 81.4 & 80.2 & 84.7 & 85.5 & 89.6 & 84.4 & 80.9 & 82.6 & 84.4 & 4.3 & 7.1 & 83.5 & \underline{82.2} & 76.8 & 84.2 & 82.3 & 4.8 & 11.7 \\
ViM & 92.4 & 80.2 & 78.4 & 82.6 & 85.4 & 90.3 & 83.8 & 81.7 & 82.2 & 84.1 & 4.6 & 9.2 & 81.0 & 79.8 & 73.4 & 84.5 & 80.5 & 6.7 & 17.8 \\
NNGuide & 90.5 & 81.5 & 79.0 & 84.7 & 88.5 & 89.7 & 85.6 & 82.5 & 82.4 & 84.9 & 3.8 & 7.1 & 84.5 & 80.1 & 74.3 & 84.6 & 81.5 & 5.6 & 16.5 \\
ActSub & 86.7 & \underline{84.1} & 77.8 & \textbf{91.8} & 87.7 & 87.6 & 85.8 & 81.2 & 76.7 & 84.4 & 4.3 & 8.4 & \textbf{88.5} & 80.5 & 71.2 & 76.0 & 79.9 & 7.2 & 69.6 \\
HEAT$^\ddagger$ & \underline{92.7} & 84.0 & 80.3 & 87.3 & \underline{89.7} & \underline{90.8} & 85.4 & 83.2 & \underline{83.2} & \underline{86.3} & \underline{2.4} & \underline{4.6} & 85.5 & 82.0 & 80.1 & 86.1 & \underline{83.7} & \underline{3.5} & 10.1 \\
COMBOOD$^\dagger$ & \textbf{95.1} & \textbf{87.6} & \textbf{84.9} & 82.2 & 89.0 & 89.9 & \textbf{87.8} & 84.4 & 74.9 & 86.2 & 2.5 & 10.0 & 82.8 & 81.9 & 81.7 & 86.8 & 83.4 & 3.7 & 10.6 \\
MME & 35.7 & 64.1 & 55.6 & \underline{89.7} & 86.7 & 90.4 & 83.1 & 82.0 & 59.8 & 71.9 & 16.8 & 59.4 & \underline{87.1} & 74.1 & 77.8 & 84.9 & 80.5 & 6.6 & 25.7 \\
\midrule
\textbf{\ours} & 92.5 & 83.8 & 80.5 & 87.3 & \underline{89.7} & \textbf{91.0} & \underline{87.1} & \underline{85.2} & \textbf{84.8} & \textbf{86.9} & \textbf{1.8} & \textbf{4.4} & 86.4 & \textbf{85.2} & 82.0 & \textbf{87.2} & \textbf{85.6} & \textbf{1.6} & \textbf{6.7} \\
\bottomrule
\end{tabular}

    }
    \vspace{-1.5ex}
    \label{tab:benchmark}\label{tab:panel}
\end{table}
\begin{table}[t]
    \centering\scriptsize\setlength{\tabcolsep}{2.0pt}
    \caption{\textbf{FPR95 for the settings and models of Table~\ref{tab:benchmark}} (lower is better), with the same layout. Regret is the FPR95 gap to the lowest of the 25 scores on each setting or model.}
    \vspace{-2ex}
    \resizebox{\linewidth}{!}{
    \begin{tabular}{lrrrrrrrrrrrr|rrrrrrr}
\toprule
& \multicolumn{12}{c|}{9 benchmark settings} & \multicolumn{7}{c}{30 ImageNet models} \\
\cmidrule(lr){2-13}\cmidrule(lr){14-20}
& \multicolumn{10}{c}{FPR95} & \multicolumn{2}{c|}{Regret} & \multicolumn{5}{c}{FPR95} & \multicolumn{2}{c}{Regret} \\
\cmidrule(lr){2-11}\cmidrule(lr){12-13}\cmidrule(lr){14-18}\cmidrule(lr){19-20}
Score & \makecell[c]{R18 \\ (C10)} & \makecell[c]{R18 \\ (C100)} & WRN & R50 & ViT & Swin & CNX & DeiT & EffB0 & Mean & Mean & Max & CE & Other & BCE & Trf. & All & Mean & Max \\
\midrule
MSP & 53.6 & 79.2 & 83.6 & 74.5 & 56.9 & 51.9 & 66.0 & 68.9 & 71.3 & 67.3 & 23.6 & 40.1 & 71.9 & 72.5 & 71.3 & 63.6 & 69.8 & 20.2 & 40.1 \\
GEN & 39.8 & 76.5 & 81.3 & 70.4 & 46.9 & 42.6 & 55.8 & 63.6 & 67.4 & 60.5 & 16.8 & 36.0 & 66.2 & 68.6 & 68.0 & 56.2 & 64.6 & 15.0 & 36.0 \\
TRIM & 39.6 & 80.1 & 82.2 & 79.5 & 58.0 & 57.6 & 58.6 & 65.6 & 78.5 & 66.6 & 22.9 & 45.1 & 73.5 & 73.7 & 73.5 & 63.4 & 70.9 & 21.2 & 45.1 \\
MaxLogit & 40.6 & 77.6 & 82.2 & 68.7 & 50.7 & 45.0 & 64.5 & 68.0 & 72.6 & 63.3 & 19.6 & 34.3 & 66.0 & 74.7 & 82.3 & 61.6 & 70.2 & 20.6 & 43.4 \\
Energy & 39.7 & 76.5 & 81.8 & 67.9 & 52.0 & 45.1 & 70.1 & 74.0 & 80.9 & 65.3 & 21.6 & 33.5 & 66.1 & 84.9 & 88.6 & 67.0 & 76.2 & 26.6 & 47.0 \\
LogitGap & 59.0 & 78.6 & 82.3 & 70.3 & 49.0 & 44.5 & 59.2 & 66.0 & 68.9 & 64.2 & 20.5 & 35.9 & 66.0 & 71.1 & 69.2 & 58.0 & 66.2 & 16.5 & 35.9 \\
GradNorm & 79.5 & 77.3 & 93.6 & 55.7 & 89.9 & 87.0 & 98.7 & 97.6 & 89.4 & 85.4 & 41.7 & 55.0 & 68.9 & 95.4 & 89.2 & 83.4 & 85.2 & 35.5 & 54.9 \\
ReAct & 40.6 & 74.5 & 80.0 & 51.5 & 46.5 & 39.7 & 60.1 & 71.6 & 72.5 & 59.7 & 15.9 & 29.9 & 60.5 & 96.6 & 95.4 & 63.9 & 79.3 & 29.7 & 55.0 \\
DICE & 59.6 & 77.9 & 84.7 & 54.5 & 81.3 & 70.5 & 79.6 & 80.3 & 98.5 & 76.3 & 32.6 & 43.9 & 63.9 & 96.7 & 85.0 & 76.8 & 82.2 & 32.5 & 52.9 \\
ASH-S & 99.7 & 83.0 & 90.4 & 40.5 & 98.9 & 86.6 & 99.4 & 99.3 & 99.2 & 88.6 & 44.8 & 75.2 & 47.8 & 77.4 & 75.8 & 95.3 & 75.1 & 25.4 & 61.1 \\
SCALE & 99.8 & 88.5 & 93.4 & 38.4 & 95.1 & 45.9 & 98.3 & 82.0 & 99.0 & 82.3 & 38.5 & 75.3 & 47.3 & 77.4 & 83.6 & 78.4 & 71.5 & 21.8 & 57.3 \\
KNN & 44.1 & 72.1 & \underline{70.8} & 61.8 & 51.4 & 53.7 & 58.6 & 76.9 & 69.8 & 62.1 & 18.4 & 27.4 & 61.5 & 68.3 & 67.8 & 64.6 & 65.7 & 16.0 & 29.3 \\
SHE & 49.7 & 77.6 & 87.1 & 55.8 & \underline{41.5} & 48.0 & 55.4 & 60.3 & 72.8 & 60.9 & 17.2 & 37.0 & 68.2 & 77.6 & 71.5 & 60.6 & 70.0 & 20.4 & 50.6 \\
MDS & 64.0 & 89.7 & 75.8 & 82.6 & 59.1 & 52.5 & 55.9 & 75.7 & 77.8 & 70.4 & 26.6 & 48.2 & 85.1 & 63.8 & 70.5 & 61.5 & 69.1 & 19.4 & 50.9 \\
MDS++ & 39.9 & 70.9 & 72.8 & 55.8 & 44.7 & 42.9 & 53.2 & 63.0 & 65.2 & 56.5 & 12.8 & \textbf{23.1} & 60.7 & \underline{61.2} & \underline{61.0} & 54.5 & 59.2 & 9.6 & \underline{24.0} \\
RMDS++ & 43.2 & 73.4 & 73.3 & 62.9 & 46.0 & 47.0 & 54.8 & \textbf{60.0} & 64.3 & 58.3 & 14.6 & 28.5 & 63.9 & 72.8 & 72.2 & 54.4 & 65.7 & 16.1 & 30.2 \\
fDBD & 48.4 & 76.8 & 74.8 & 63.0 & 55.2 & 48.2 & 61.8 & 73.7 & 75.2 & 64.1 & 20.4 & 29.0 & 63.7 & 73.4 & 72.0 & 62.5 & 68.0 & 18.4 & 28.6 \\
NCI & 47.8 & 76.5 & 77.5 & 61.8 & 49.9 & 45.2 & 61.0 & 72.5 & 71.8 & 62.7 & 18.9 & 28.7 & 63.1 & 66.3 & 87.0 & 61.9 & 67.2 & 17.5 & 43.7 \\
ViM & 39.0 & 76.2 & 76.5 & 67.8 & 56.3 & 45.3 & 54.1 & 73.5 & 66.8 & 61.7 & 18.0 & 33.4 & 67.5 & 64.7 & 87.6 & 60.7 & 67.4 & 17.7 & 46.2 \\
NNGuide & 43.1 & 74.6 & 77.6 & 52.8 & 47.1 & 44.8 & 59.0 & 74.5 & 64.4 & 59.8 & 16.1 & 27.5 & 55.5 & 68.4 & 87.6 & 63.0 & 66.5 & 16.9 & 45.3 \\
ActSub & 56.6 & \underline{64.7} & 77.2 & \textbf{34.4} & 53.6 & 55.4 & 60.2 & 81.7 & 74.0 & 62.0 & 18.2 & 32.1 & \textbf{42.7} & 66.3 & 81.2 & 68.6 & 63.4 & 13.7 & 49.8 \\
HEAT$^\ddagger$ & \underline{35.1} & 66.9 & 76.6 & 48.2 & \textbf{37.8} & \textbf{35.1} & 52.7 & 63.3 & \underline{62.4} & 53.1 & 9.4 & 26.5 & 52.8 & 63.1 & 73.4 & \textbf{52.7} & 59.3 & 9.6 & 27.5 \\
COMBOOD$^\dagger$ & \textbf{24.5} & \textbf{47.8} & \textbf{50.1} & 60.6 & 42.7 & 41.1 & \textbf{49.2} & 61.4 & 78.0 & \textbf{50.6} & \textbf{6.9} & 26.2 & 59.0 & 62.6 & \textbf{60.8} & \underline{53.2} & \underline{59.0} & \underline{9.4} & 26.2 \\
MME & 99.2 & 82.4 & 89.8 & \underline{38.3} & 53.6 & 42.5 & 55.9 & 72.1 & 86.2 & 68.9 & 25.2 & 74.7 & \underline{47.1} & 64.3 & 82.6 & 59.8 & 61.5 & 11.9 & 45.4 \\
\midrule
\textbf{\ours} & 36.8 & 67.8 & 75.7 & 48.4 & 42.3 & \underline{37.2} & \underline{51.9} & \underline{60.2} & \textbf{54.6} & \underline{52.8} & \underline{9.1} & \underline{25.6} & 51.6 & \textbf{54.7} & 69.0 & \textbf{52.7} & \textbf{55.4} & \textbf{5.7} & \textbf{23.2} \\
\bottomrule
\end{tabular}

    }
    \vspace{-1.5ex}
    \label{tab:benchfpr}
\end{table}

\vspace{0.5ex}\textbf{Metrics and Baselines.} 
We report AUROC (Table~\ref{tab:benchmark}) and FPR95 (Table~\ref{tab:benchfpr}).
To measure the cost of using one score across models, define
\begin{equation}
    R_{m,j}=\max_{b\in\mathcal B\cup\{\mathrm{\ours}\}}\operatorname{AUROC}_{b,j}
                    -\operatorname{AUROC}_{m,j},
    \label{eq:regret}
\end{equation}
where $\mathcal B$ is the set of evaluated baselines, $m$ indexes methods, and $j$ indexes settings or checkpoints.
Regret is zero for the best score on each model; mean and maximum regret summarize $R_{m,j}$ across the evaluated models. FPR95 regret is defined in the same way with the sign reversed.
For each setting or checkpoint, the reported AUROC is the average over its eight OOD datasets, and regret is computed from these averages.
The baselines cover output scores, activation modification, class distances, neighbors, and hybrids.

\subsection{Standard OOD Benchmark Performance and Cross-Model Robustness}

\begin{table}[t]
    \centering
    \begin{minipage}[t]{0.33\textwidth}
    \centering\footnotesize\setlength{\tabcolsep}{1.7pt}
    \captionsetup{justification=raggedright,singlelinecheck=false}
    \caption{\textbf{Near/far-OOD AUROC.} Four strongest baselines of Table~\ref{tab:benchmark}; marks rank all 25 scores.}
    \label{tab:nearfar}
    \vspace{-1ex}\begin{tabular}{lrrrr}
\toprule
& \multicolumn{2}{c}{CIFAR} & \multicolumn{2}{c}{ImageNet} \\
\cmidrule(lr){2-3}\cmidrule(lr){4-5}
Score & Near & Far & Near & Far \\
\midrule
MDS++ & 78.5 & 86.7 & 82.7 & 87.8 \\
RMDS++ & \textbf{82.3} & 85.5 & 82.5 & 87.6 \\
HEAT & \underline{82.1} & \underline{86.9} & \underline{83.6} & \underline{88.4} \\
COMBOOD & 79.8 & \textbf{92.3} & 81.9 & 86.4 \\
\midrule
\textbf{\ours} & 81.9 & 86.8 & \textbf{84.1} & \textbf{89.6} \\
\bottomrule
\end{tabular}

    \end{minipage}\hfill
    \begin{minipage}[t]{0.66\textwidth}
    \centering\footnotesize\setlength{\tabcolsep}{1.1pt}
    \captionsetup{justification=raggedright,singlelinecheck=false}
    \caption{
    \textbf{Class correspondence contributes beyond the two scalar scores.} 
    The fitted branches are identical across rows. 
    Full and 2/class report nine-setting mean AUROC.
    All rows reuse the fitted potentials $a_c=\kappa_l\ell_c$ and $b_c=-\kappa_m d_c^2$. 
    Probability weighting uses $p=\operatorname{softmax}(a)$, so the control is exactly $S-A$.}
    \label{tab:matchedfusion}
    \vspace{-1ex}\begin{tabular}{lrrrr}
\toprule
Combination & Full & 2/class & IN mean & IN max reg. \\
\midrule
Classifier only: $A$ & 80.66 & 80.71 & 77.70 & 26.09 \\
Feature only: $B$ & 85.23 & 82.76 & 82.06 & 15.61 \\
Scalar fusion: $A+B$ & \underline{86.69} & \underline{85.19} & 84.58 & \underline{9.03} \\
Prob.\ weighting: $\LSE_c(\log p_c{+}b_c)$ & 86.31 & 84.97 & \underline{84.99} & 10.15 \\
\textbf{Class-wise: $\LSE_c(a_c{+}b_c)$ (\ours{})} & \textbf{86.89} & \textbf{85.39} & \textbf{85.58} & \textbf{6.70} \\
\bottomrule
\end{tabular}

    \end{minipage}
    \vspace{-1.5ex}
\end{table}
Table~\ref{tab:benchmark} shows that with full ID calibration, \ours{} has \textbf{the smallest maximum regret} on both the nine settings (4.4, versus 4.6 for HEAT) and the 30-checkpoint panel (6.7, versus 7.9 for fDBD), and \textbf{the smallest mean regret} (1.8 and 1.6, versus 2.4 and 3.5 for HEAT). Its mean AUROC is also the highest on both (86.9 and 85.6, versus 86.3 and 83.7 for HEAT). These differences hold across checkpoints, OOD sets, and calibration draws: paired 95\% confidence intervals exclude zero for each of the strongest baselines (Table~\ref{tab:stats} in Appendix~\ref{app:additional}). COMBOOD performs better on the three CIFAR settings, whereas \ours{} performs better on five of the six ImageNet settings. 
 
Group-level results reveal different strengths rather than a common ranking. \ours{} is below ActSub on one-hot cross-entropy CNNs and below GEN and TRIM on BCE-trained heads, but has the highest mean AUROC over the complete panel and the smallest mean and maximum checkpoint-level regret.  %
Further checkpoint-level results are described in Appendix~\ref{app:additional}.
Table~\ref{tab:benchfpr} reports FPR95 with the same layout. On the nine settings, COMBOOD's lead in mean FPR95 comes from the three CIFAR settings; on the 30-checkpoint panel, \ours{} has the lowest mean FPR95 and the smallest mean and maximum FPR95 regret.
Table~\ref{tab:nearfar} separates near- and far-OOD sets: \ours{} leads both ImageNet splits and stays within 0.4 points of the best CIFAR near-OOD score, whereas the CIFAR leaders, RMDS++ and COMBOOD, score below \ours{} on both ImageNet splits.

\vspace{0.5ex}\textbf{Controlled Training Interventions.} 
On the eight controlled ResNet-50 models, \ours{} leads all 24 baselines in mean AUROC (85.6), mean regret (2.4), and maximum regret (4.7), versus 84.6, 3.5, and 6.3 for HEAT. Table~\ref{tab:allmodels} in Appendix~\ref{app:additional} lists the per-model results. 
It trails ActSub on the plain cross-entropy models and leads every baseline under label smoothing and mixup.

\vspace{0.5ex}\textbf{Larger Pretrained Models.} We further evaluate three larger models fine-tuned on ImageNet-1k: CLIP ViT-L/14, SigLIP SO400M, and EVA02-L, with 300M to 430M parameters (Appendix~\ref{app:additional}). With full calibration, \ours{} is within 0.6 AUROC of the best of the 25 scores on each model (Table~\ref{tab:large}); across balanced budgets, it is the best in 9 of the 21 model--budget pairs (Table~\ref{tab:largebudget}).

\subsection{Matched Combination Controls}\label{sec:matched}

Table~\ref{tab:matchedfusion} holds both fitted branches fixed and changes only their combination. On the 30-model panel, preserving class correspondence increases mean AUROC from 84.58 for scalar fusion to 85.58 and improves on 26 checkpoints. Retaining the classifier level also contributes: probability weighting, which removes A but preserves correspondence, reaches 84.99.

\subsection{Calibration Efficiency}\label{sec:budget}

Figure~\ref{fig:teaser}c shows performance across balanced per-class calibration budgets (nine-setting means over four draws); Table~\ref{tab:budgetsettings} lists the five strongest sample-dependent scores at full calibration (all in Appendix~\ref{app:additional}) and the two strongest budget-insensitive scores.
With one sample per class, \ours{} reaches 84.6, above NCI (84.5) and GEN (83.9).
At this budget, the class-wise blend weights $\rho_c$ are effectively zero, so the centers rely almost entirely on their classifier-derived priors.
With two samples per class, \ours{} reaches 85.3, well above MDS++ (77.6), and from this budget on it exceeds GEN in every setting; with 20 it reaches 86.6, 0.3 points below full calibration. Replacing the calibration labels with the classifier's predictions changes the nine-setting mean AUROC by at most 0.4 at any budget (Table~\ref{tab:labelfree} in Appendix~\ref{app:additional}).

\begin{table}[t]
    \centering
    \begin{minipage}[t]{0.55\textwidth}
    \centering\footnotesize\setlength{\tabcolsep}{1.3pt}
    \captionsetup{justification=raggedright,singlelinecheck=false}
    \caption{\textbf{Balanced per-class calibration budgets.} Nine-setting mean AUROC over four draws, for the five strongest calibration-dependent baselines ({\setlength{\fboxsep}{1pt}\colorbox{calibdependent}{\strut pale blue}}) and the two strongest budget-insensitive scores ({\setlength{\fboxsep}{1pt}\colorbox{budgetinsensitive}{\strut pale orange}}) (all scores in Table~\ref{tab:budgetall}). --: undefined; $^*$successful draws only. $^\dagger$Needs multi-layer features; $^\ddagger$trains energy networks.}\label{tab:budgetsettings}
    \vspace{-1ex}\definecolor{calibdependent}{RGB}{237,244,252}
\definecolor{budgetinsensitive}{RGB}{253,242,228}

\begin{tabular}{lrrrrrrrr}
\toprule
Score & 1 & 2 & 3 & 5 & 10 & 20 & 50 & Full \\
\midrule
\rowcolor{calibdependent}
MDS++ & -- & 77.6 & 81.0 & 83.3 & 84.0 & 84.7 & 84.6 & 85.5 \\
\rowcolor{calibdependent}
RMDS++ & -- & 71.7 & 80.8 & 79.7 & 84.9 & 85.2 & 79.1 & 85.4 \\
\rowcolor{calibdependent}
CTM & 79.0 & 82.6 & 83.6 & 84.7 & 85.1 & 85.6 & 85.8 & 85.9 \\
\rowcolor{calibdependent}
HEAT$^\ddagger$ & 79.2 & 76.0 & 81.4 & 84.5 & 85.4 & 85.9 & 85.4 & 86.3 \\
\rowcolor{calibdependent}
COMBOOD$^\dagger$ & 77.7$^*$ & 77.7$^*$ & 78.0$^*$ & 78.0$^*$ & 77.8 & 77.8 & 82.9 & 86.2 \\
\midrule
\rowcolor{budgetinsensitive}
NCI & 84.5 & 84.4 & 84.4 & 84.5 & 84.4 & 84.4 & 84.4 & 84.4 \\
\rowcolor{budgetinsensitive}
GEN & 83.9 & 83.9 & 83.9 & 83.9 & 83.9 & 83.9 & 83.9 & 83.9 \\
\midrule
\textbf{\ours} & \textbf{84.6} & \textbf{85.3} & \textbf{85.7} & \textbf{86.0} & \textbf{86.3} & \textbf{86.6} & \textbf{86.7} & \textbf{86.9} \\
\bottomrule
\end{tabular}
    \end{minipage}\hfill
    \begin{minipage}[t]{0.43\textwidth}
    \centering\footnotesize\setlength{\tabcolsep}{1.5pt}
    \captionsetup{justification=raggedright,singlelinecheck=false}
    \caption{\textbf{Center and covariance estimation.} Upper rows vary the class centers under our covariance; lower rows vary the covariance with our centers. Nine-setting mean AUROC over four draws.}\label{tab:refcontrol}
    \vspace{-1ex}\begin{tabular}{lrrrrr}
\toprule
Estimator & 1 & 2 & 5 & 20 & Full \\
\midrule
\multicolumn{6}{l}{\textit{Centers (our covariance)}} \\
Sample means & 83.6 & 84.8 & 85.9 & \textbf{86.6} & \textbf{86.9} \\
Classifier priors & \textbf{84.6} & 85.2 & 85.5 & 85.8 & 86.1 \\
\midrule
\multicolumn{6}{l}{\textit{Covariance (our centers)}} \\
Sample covariance & 80.7 & 84.2 & 82.8 & 86.2 & \textbf{86.9} \\
Isotropic & \textbf{84.6} & \textbf{85.3} & 85.7 & 86.0 & 86.1 \\
\midrule
\textbf{\ours} & \textbf{84.6} & \textbf{85.3} & \textbf{86.0} & \textbf{86.6} & \textbf{86.9} \\
\midrule
Blend weight $\bar\rho$ & 0.00 & 0.47 & 0.67 & 0.88 & 1.00 \\
Shrinkage weight $\bar\lambda$ & 1.00 & 0.64 & 0.35 & 0.15 & 0.00 \\
\bottomrule
\end{tabular}

    \end{minipage}
    \vspace{-1.5ex}
\end{table}

Table~\ref{tab:refcontrol} varies one part of the reference at a time. With our covariance, classifier-derived priors outperform sample centers at one and two samples per class (84.6 versus 83.6 and 85.2 versus 84.8), whereas sample centers are stronger from five samples per class onward as their estimates improve. \ours's adaptive blend matches the better of the two at every budget and exceeds both at two and five samples per class.
With our centers, the sample covariance stays below our shrinkage at every budget except full calibration, by 3.9 points at one sample per class, whereas our shrinkage matches the isotropic metric when samples are scarce and exceeds it at full calibration (86.9 versus 86.1).

\section{Conclusion}\label{sec:conclusion}

We propose \ours, a post-hoc procedure that combines classifier and feature evidence within corresponding classes and estimates the feature reference using classifier-derived priors. 
The resulting score improves aggregate detection performance and reduces the worst observed checkpoint-level gap across the evaluated models, while remaining effective with limited calibration data. 
Gains are not uniform, motivating further study of both the reference assumptions and evidence combination.

\subsection*{AI use statement}
In this work, we used generative AI tools to port the released code of the baselines to our evaluation setting, to give feedback on design choices of the method, and to polish figures, tables, and writing.
The authors made all design decisions and validated them experimentally.
We did not use them for any other task that requires disclosure under the ICLR 2027 AI policy.
We have reviewed all AI-assisted work: we checked the reported numbers against the result files that produced them, checked the baseline implementations against the released code and papers, and verified the cited references.
We take responsibility for the final content of this work, including text, claims or artifacts produced with the aid of generative AI.

\subsection*{Reproducibility statement}
Section~\ref{sec:method} and Appendix~\ref{app:estimator} specify the complete procedure, including the center and covariance estimators, the numerical conventions, and the temperature fitting.
Section~\ref{sec:experiments} and Appendix~\ref{app:protocol} list the checkpoint sources, the OOD datasets, the calibration protocols, the baseline configurations, and the training recipe of the eight controlled ResNet-50 models; all other checkpoints are publicly released.
Budget results average four random draws of the per-class calibration samples.
Appendix~\ref{app:additional} reports checkpoint-level AUROC and near- and far-OOD results, and Appendix~\ref{app:perood} reports per-OOD AUROC and FPR95.
Code is available at \url{https://github.com/JinMoYang/ONE-OOD}.

\bibliographystyle{iclr2027_conference}
\bibliography{main}

\appendix
\clearpage
\section{Evaluation Protocol}\label{app:protocol}

\paragraph{Datasets.}
For ImageNet, the near-OOD sets are SSB-hard~\citep{vaze2022openset}, NINCO~\citep{bitterwolf2023ninco}, and ImageNet-O~\citep{hendrycks2021nae}; the far-OOD sets are Places, SUN, iNaturalist, Textures, and OpenImage-O.
For CIFAR, the near-OOD sets are the other CIFAR dataset and Tiny-ImageNet, and the far-OOD sets are SVHN, Places365, LSUN, iSUN, Textures, and MNIST.
Each reported setting-level AUROC or FPR95 is the unweighted mean over its eight OOD sets; aggregate means weight checkpoints or benchmark settings equally.
FPR95 is the fraction of OOD examples accepted at a threshold retaining 95\% of ID examples.
ImageNet images are resized to 224$\times$224 pixels and normalized with the mean and standard deviation of each checkpoint's configuration.

\paragraph{Checkpoint Panel.}
The nine benchmark settings use the OpenOOD v1.5 ResNet-18 checkpoints for CIFAR-10 and CIFAR-100, the RobustBench AugMix WRN-40-2 for CIFAR-100, and for ImageNet the torchvision ResNet-50 (V1), the timm ViT-B/16 (AugReg, ImageNet-21k pretraining with ImageNet-1k fine-tuning), ConvNeXt-B, DeiT-B/16, and EfficientNet-B0, and the Hugging Face Swin-B; the ResNet-50, ViT-B/16, ConvNeXt-B, and DeiT-B/16 checkpoints also belong to the panel below.
The 30 ImageNet checkpoints consist of ten ResNet-50 configurations, twelve torchvision V1/V2 models from six other architecture families, and eight transformer/ConvNeXt models; Table~\ref{tab:panelckpts} lists them with their sources.
The controlled ImageNet comparison trains ResNet-50 from one random initialization for 30 epochs with SGD (Nesterov momentum 0.9, learning rate 0.1, batch size 256, one warmup epoch then cosine decay, weight decay $10^{-4}$, random-resized crops and horizontal flips) and changes one factor per model: GELU activations, an affine LayerNorm before the classifier, label smoothing 0.1, one-hot BCE, input mixup with $\mathrm{Beta}(1,1)$, doubled weight decay, and a 90-epoch schedule.
The nine-setting benchmark measures OOD performance on public checkpoints, and the public ImageNet panel measures robustness across pretrained models.
Public ImageNet recipe comparisons change several factors together, whereas each controlled configuration changes one specified factor.
Table~\ref{tab:allmodels} gives the checkpoint-level values used in the main analysis.

\begingroup\small
\begin{longtable}{lll}
\caption{The 30 public ImageNet checkpoints of the panel. Figure labels are the axis labels of Figures~\ref{fig:teaser} and~\ref{fig:evidence}; table labels are the row names of Table~\ref{tab:allmodels}.}\label{tab:panelckpts}\\
\toprule Figure label & Table label & Source \\
\midrule\endfirsthead
\toprule Figure label & Table label & Source \\
\midrule\endhead
\bottomrule\endfoot
\multicolumn{3}{l}{\textit{CE: torchvision V1 CNNs with one-hot cross-entropy}} \\
R50 V1 & R50 V1 plain CE & torchvision \texttt{resnet50}, \texttt{IMAGENET1K\_V1} \\
R152 & tv R152 V1 & torchvision \texttt{resnet152}, \texttt{IMAGENET1K\_V1} \\
RX101 & tv RX101 V1 & torchvision \texttt{resnext101\_32x8d}, \texttt{IMAGENET1K\_V1} \\
WR101 & tv WR101 V1 & torchvision \texttt{wide\_resnet101\_2}, \texttt{IMAGENET1K\_V1} \\
RegY & tv RegY16 V1 & torchvision \texttt{regnet\_y\_16gf}, \texttt{IMAGENET1K\_V1} \\
MNv2 & tv MNv2 V1 & torchvision \texttt{mobilenet\_v2}, \texttt{IMAGENET1K\_V1} \\
MNv3 & tv MNv3-L V1 & torchvision \texttt{mobilenet\_v3\_large}, \texttt{IMAGENET1K\_V1} \\
\midrule
\multicolumn{3}{l}{\textit{Other: torchvision V2 CNNs and four other ResNet-50 recipes}} \\
bt & R50 bt & timm \texttt{resnet50.bt\_in1k} \\
LS & R50 gluon LS & timm \texttt{resnet50.gluon\_in1k} \\
am & R50 am AugMix & timm \texttt{resnet50.am\_in1k} \\
ram & R50 ram AugMix+RA & timm \texttt{resnet50.ram\_in1k} \\
R50 V2 & R50 V2 LS+mixup & torchvision \texttt{resnet50}, \texttt{IMAGENET1K\_V2} \\
R152 & tv R152 V2 & torchvision \texttt{resnet152}, \texttt{IMAGENET1K\_V2} \\
RX101 & tv RX101 V2 & torchvision \texttt{resnext101\_32x8d}, \texttt{IMAGENET1K\_V2} \\
WR101 & tv WR101 V2 & torchvision \texttt{wide\_resnet101\_2}, \texttt{IMAGENET1K\_V2} \\
RegY & tv RegY16 V2 & torchvision \texttt{regnet\_y\_16gf}, \texttt{IMAGENET1K\_V2} \\
MNv2 & tv MNv2 V2 & torchvision \texttt{mobilenet\_v2}, \texttt{IMAGENET1K\_V2} \\
MNv3 & tv MNv3-L V2 & torchvision \texttt{mobilenet\_v3\_large}, \texttt{IMAGENET1K\_V2} \\
\midrule
\multicolumn{3}{l}{\textit{BCE: ResNet-50 with per-class BCE}} \\
a3 & R50 a3 BCE short & timm \texttt{resnet50.a3\_in1k} \\
a1 & R50 a1 BCE+mixup & timm \texttt{resnet50.a1\_in1k} \\
a1h & R50 a1h BCE & timm \texttt{resnet50.a1h\_in1k} \\
GN & R50 GN a1h & timm \texttt{resnet50\_gn.a1h\_in1k} \\
\midrule
\multicolumn{3}{l}{\textit{Trf.: transformers and ConvNeXt}} \\
ViT & ViT augreg IN-1k & timm \texttt{vit\_base\_patch16\_224.augreg\_in1k} \\
SAM & ViT SAM IN-1k & timm \texttt{vit\_base\_patch16\_224.sam\_in1k} \\
ViT21k & ViT augreg2 21k & timm \texttt{vit\_base\_patch16\_224.augreg2\_in21k\_ft\_in1k} \\
DeiT & DeiT-B & timm \texttt{deit\_base\_patch16\_224.fb\_in1k} \\
DeiT3 & DeiT3-B & timm \texttt{deit3\_base\_patch16\_224.fb\_in1k} \\
Swin & Swin timm in1k & timm \texttt{swin\_base\_patch4\_window7\_224.ms\_in1k} \\
CNX & ConvNeXt IN-1k & timm \texttt{convnext\_base.fb\_in1k} \\
CNX22k & ConvNeXt 22k & timm \texttt{convnext\_base.fb\_in22k\_ft\_in1k} \\
\end{longtable}

\endgroup

\paragraph{Calibration Budgets.}
Full calibration uses the ID training set.
Balanced budgets take $k$ examples per class; budget results average four random draws.

\paragraph{Correct-Classification Filter.}
The correct-classification filter (Section~\ref{sec:estimation}) removes misclassified calibration examples from the class statistics. Table~\ref{tab:filter} reports, at each balanced budget, the fraction of excluded examples and the fraction of classes left without a usable example, averaged over the checkpoints of the nine settings, the panel, and the larger models (maximum in parentheses). A class without a usable example takes its classifier-derived prior as its center, and misclassified examples still enter the global mean $\mu_G$ and the fit of both scales.

\begin{table}[H]\centering\small
    \caption{\textbf{Correct-classification filter across balanced budgets.} Mean over checkpoints (each averaged over four draws), with the maximum in parentheses.}\label{tab:filter}
    \begin{tabular}{lcc}
\toprule
Images per class & Excluded examples (\%) & Classes without a usable example (\%) \\
\midrule
1 & 8.7 (22.9) & 8.68 (22.88) \\
2 & 9.0 (22.7) & 1.60 (6.93) \\
3 & 8.7 (22.3) & 0.36 (2.22) \\
5 & 8.8 (22.6) & 0.06 (0.35) \\
10 & 8.9 (22.9) & 0.00 (0.05) \\
20 & 8.9 (22.9) & 0.00 (0.00) \\
50 & 8.7 (22.5) & 0.00 (0.00) \\
\bottomrule
\end{tabular}

\end{table}

\paragraph{Classifier Heads.}
All logit-based quantities use the cached logits of each model.
Methods that require the classifier weights, including \ours{} for its center prior, use the stored head of the model.
For the twelve torchvision panel models, the head is recovered by least squares from the full set of cached features and logits; the recovered weights match the stored weights to a relative error below $10^{-5}$.

\paragraph{Accuracy and Fitted Scales.}
Table~\ref{tab:accscales} lists the top-1 accuracy of every checkpoint and the scales that \ours{} fits at full calibration.

\begingroup\small
\begin{longtable}{lrrr}
\caption{\textbf{Top-1 accuracy and fitted scales.} Top-1 accuracy (\%) of each checkpoint on the ID test set used for OOD evaluation, and the scales $\kappa_l$ and $\kappa_m$ that \ours{} fits at full calibration (Section~\ref{sec:calibration}).}\label{tab:accscales}\\
\toprule Model & Top-1 & $\kappa_l$ & $\kappa_m$ \\
\midrule\endfirsthead
\toprule Model & Top-1 & $\kappa_l$ & $\kappa_m$ \\
\midrule\endhead
\bottomrule\endfoot
\multicolumn{4}{l}{\textit{Nine benchmark settings}} \\
CIFAR-10 ResNet-18 & 94.7 & 1.66 & 0.0222 \\
CIFAR-100 ResNet-18 & 77.3 & 1.88 & 0.0330 \\
CIFAR-100 WRN-40-2 & 76.3 & 1.98 & 0.0703 \\
ImageNet ResNet-50 & 74.4 & 1.09 & 0.0122 \\
ImageNet ViT-B/16 & 85.1 & 1.37 & 0.0067 \\
ImageNet Swin-B & 84.8 & 1.34 & 0.0063 \\
ImageNet ConvNeXt-B & 83.9 & 1.27 & 0.0022 \\
ImageNet DeiT-B & 81.7 & 1.46 & 0.0088 \\
ImageNet EfficientNet-B0 & 76.2 & 1.44 & 0.0144 \\
\midrule
\multicolumn{4}{l}{\textit{CE: torchvision V1 CNNs with one-hot cross-entropy}} \\
R50 V1 plain CE & 74.4 & 1.09 & 0.0122 \\
tv R152 V1 & 77.2 & 1.04 & 0.0103 \\
tv RX101 V1 & 78.4 & 1.04 & 0.0096 \\
tv WR101 V1 & 77.8 & 1.31 & 0.0096 \\
tv RegY16 V1 & 79.9 & 1.24 & 0.0094 \\
tv MNv2 V1 & 69.8 & 1.09 & 0.0266 \\
tv MNv3-L V1 & 71.5 & 1.17 & 0.0249 \\
\midrule
\multicolumn{4}{l}{\textit{Other: torchvision V2 CNNs and four other ResNet-50 recipes}} \\
R50 bt & 77.7 & 1.47 & 0.0079 \\
R50 gluon LS & 76.1 & 1.40 & 0.0074 \\
R50 am AugMix & 78.2 & 1.59 & 0.0081 \\
R50 ram AugMix+RA & 77.5 & 1.53 & 0.0026 \\
R50 V2 LS+mixup & 80.2 & 1.85 & 0.0045 \\
tv R152 V2 & 81.9 & 1.50 & 0.0032 \\
tv RX101 V2 & 82.7 & 1.90 & 0.0038 \\
tv WR101 V2 & 82.1 & 1.52 & 0.0034 \\
tv RegY16 V2 & 82.5 & 1.58 & 0.0034 \\
tv MNv2 V2 & 70.8 & 1.90 & 0.0131 \\
tv MNv3-L V2 & 74.4 & 1.51 & 0.0116 \\
\midrule
\multicolumn{4}{l}{\textit{BCE: ResNet-50 with per-class BCE}} \\
R50 a3 BCE short & 76.9 & 1.47 & 0.0070 \\
R50 a1 BCE+mixup & 79.7 & 0.98 & 0.0041 \\
R50 a1h BCE & 80.3 & 1.92 & 0.0071 \\
R50 GN a1h & 79.0 & 1.39 & 0.0061 \\
\midrule
\multicolumn{4}{l}{\textit{Trf.: transformers and ConvNeXt}} \\
ViT augreg IN-1k & 77.5 & 1.14 & 0.0058 \\
ViT SAM IN-1k & 78.8 & 1.21 & 0.0061 \\
ViT augreg2 21k & 85.1 & 1.37 & 0.0067 \\
DeiT-B & 81.7 & 1.46 & 0.0088 \\
DeiT3-B & 83.5 & 1.34 & 0.0041 \\
Swin timm in1k & 83.2 & 1.34 & 0.0036 \\
ConvNeXt IN-1k & 83.9 & 1.27 & 0.0022 \\
ConvNeXt 22k & 85.3 & 1.25 & 0.0045 \\
\midrule
\multicolumn{4}{l}{\textit{Controlled ResNet-50 models}} \\
R50 ctrl base & 72.6 & 1.13 & 0.0106 \\
R50 ctrl gelu & 73.6 & 1.15 & 0.0110 \\
R50 ctrl ln & 73.5 & 1.22 & 0.0150 \\
R50 ctrl ls & 73.2 & 1.35 & 0.0068 \\
R50 ctrl bce & 73.8 & 0.96 & 0.0067 \\
R50 ctrl mixup & 70.6 & 1.39 & 0.0080 \\
R50 ctrl wd2 & 72.1 & 1.15 & 0.0088 \\
R50 ctrl 90ep & 75.4 & 1.18 & 0.0104 \\
\midrule
\multicolumn{4}{l}{\textit{Larger models (Table~\ref{tab:large})}} \\
CLIP ViT-L/14 & 87.8 & 1.35 & 0.0046 \\
SigLIP SO400M & 89.7 & 1.35 & 0.0029 \\
EVA02-L & 89.7 & 1.51 & 0.0021 \\
\end{longtable}

\endgroup

\paragraph{Evidence-Direction Statistics.}
Feature norm is $\|z\|_2$, maximum logit is $\max_c\ell_c$, MSP is $\max_c\operatorname{softmax}(\ell)_c$, and class similarity is $\max_c x^\top\unit(\bar x_c)$.
For the concentration diagnostic, let $T(z)$ index the largest $\max(1,\lfloor .1D\rfloor)$ coordinates of the raw feature vector, and define
\begin{equation}
    r(z)=\min\!\left(30,\frac{\sum_{d=1}^D z_d}
        {\max(\sum_{d\in T(z)}z_d,10^{-6})}\right).
\end{equation}
We report the AUROC of $-r$, equivalently 100 minus the AUROC of $r$.
For nonnegative features this reflects concentration in the top channels; for signed features it is a top-channel statistic rather than a literal count of nonzero activations.

\paragraph{Score Implementations.}
MDS (raw) and MDS++ use pooled class covariance, with the latter operating on unit features; RMDS++ additionally subtracts a global-reference distance.
SHE takes the raw feature dot product with the mean of the classifier's predicted class.
KNN uses the 50th neighbor from a bank of at most 200,000 normalized ID features.
NNGuide uses ten neighbors from a confidence-weighted bank.
ReAct uses the 90th percentile of ID activations.
ASH-S keeps the 10\% largest activations of each feature vector, SCALE rescales the whole vector by the ratio of its total to its top-10\% activation mass, and DICE keeps the 30\% of weights per output unit with the largest mean contribution on ImageNet and 10\% on CIFAR, the sparsity levels of its paper; on the panel, DICE's activation mean uses the 12,812-image calibration subset.
COMBOOD combines a kNN score on penultimate features with a Mahalanobis score on the per-layer minimum and maximum activations of every activation layer (its extreme mode); we extracted these multi-layer statistics for all checkpoints in Table~\ref{tab:benchmark}.
HEAT trains a residual network on a class-conditional Gaussian-mixture energy (HEAT-GMM) with the released settings of each benchmark, using the ImageNet settings for every ImageNet model, and combines it with the Energy score by HEAT's rule: each energy is standardized on 256 calibration inputs, and the energies are summed. We keep the Energy prior of HEAT's logit term without its trained residual and omit its term on standard-deviation-pooled features, which HEAT defines only on convolutional feature maps.
MME uses the released hyperparameters of its ImageNet or CIFAR configuration, with statistics computed on the full calibration set.
All 24 baseline names and scores are shown in Table~\ref{tab:benchmark}; the regret reference comprises these 24 baselines and \ours{}.

\section{Estimator and Score Details}\label{app:estimator}

Algorithm~\ref{alg:one} summarizes calibration and scoring.

\begin{algorithm}[H]
\caption{\ours{}: calibration and scoring}\label{alg:one}
\begin{algorithmic}[1]
\Require calibration features and labels $\{(z_i,y_i)\}_{i=1}^{N}$; classifier weights $W$ and bias $\boldsymbol\beta$
\State $x_i\gets z_i/\|z_i\|_2$;\; $\mathcal I_c\gets\{i:y_i=\hat y_i=c\}$,\; $n_c\gets|\mathcal I_c|$ \Comment{Section~\ref{sec:estimation}}
\State class means $\bar x_c$, global mean $\mu_G$, within-class covariance $\widehat\Sigma_0$
\State prior centers $m_c^W=\mu_G+\alpha\widehat w_c$ \Comment{Eq.~\eqref{eq:prior}}
\State $n_0$ from $\widehat\tau^{\,2}$ and $\operatorname{tr}(\widehat\Sigma_0)$;\; $\rho_c\gets n_c/(n_c+n_0)$ \Comment{Eqs.~\eqref{eq:center}, \eqref{eq:prior_strength}}
\State $\widetilde\mu_c\gets\unit[\rho_c\bar x_c+(1-\rho_c)m_c^W]$, or $\unit(m_c^W)$ if $n_c=0$ \Comment{Eq.~\eqref{eq:center}}
\State $\widehat\Sigma$ around $\widetilde\mu_c$;\; $\lambda\gets D/(D+n_{\mathrm{eff}})$;\; $P_\lambda\gets\widehat\Sigma_\lambda^\dagger$ \Comment{Eqs.~\eqref{eq:pooled}, \eqref{eq:covariance}}
\State fit $\kappa_l$ and $\kappa_m$ separately on all calibration examples \Comment{Eq.~\eqref{eq:kappa}}
\Ensure for a test input $z$ with $x=z/\|z\|_2$: $S(z)=\LSE_c\bigl(\kappa_l\ell_c(z)-\kappa_m d_c^2(x)\bigr)$ \Comment{Eq.~\eqref{eq:score}}
\end{algorithmic}
\end{algorithm}

\paragraph{Covariance and Numerical Conventions.}
The covariance $\widehat\Sigma$ is the scatter of the correctly classified calibration examples around their class centers $\widetilde\mu_c$ (Equation~\eqref{eq:pooled}), and $\widehat\Sigma_0$ the same scatter around the class means $\bar x_c$; both are divided by the degrees of freedom, the number of examples minus the number of observed classes, and this count is $n_{\mathrm{eff}}$ in Equation~\eqref{eq:covariance}.
When the degrees of freedom fall below one, that is, when each observed class has a single correctly classified example, the covariance is the scatter of the correctly classified examples about their mean, divided by $\max(n-1,1)$ for $n$ such examples; the same matrix supplies the trace in Equations~\eqref{eq:prior_strength} and~\eqref{eq:covariance}. At one example per class this trace exceeds the discrepancy term, so $\widehat\tau^{\,2}$ is floored, $n_0$ becomes large, and every center is its classifier-derived prior. \ours{} requires at least one correctly classified calibration example.
Covariance accumulation and eigendecomposition use double precision.
The precision matrix is implemented by a symmetric pseudoinverse, retaining eigenvalues above $10^{-15}$ times the largest eigenvalue.

\paragraph{Temperature Fitting.}
For either branch evidence $E_{ic}$, we optimize
\begin{equation}
    \min_{\kappa>0}\;-\frac{1}{N}\sum_i\log
       \frac{\exp(\kappa E_{iy_i})}{\sum_c\exp(\kappa E_{ic})}.
\end{equation}
We use the calibration examples, including incorrectly classified ones, and optimize log temperature for 300 Adam steps with learning rate 0.1.
Before optimization, evidence is divided by its empirical standard deviation; the fitted temperature is converted back to the original scale.
This avoids starting large-magnitude quadratic distances in a saturated softmax regime.
\ours{} fits both scales separately on the available calibration set.
These examples include those that estimate the centers and the covariance. Each correctly classified example therefore contributes to its own class center with weight $\rho_c/n_c$, which shortens its distance to that center relative to a new ID input and favors a larger $\kappa_m$; $\kappa_l$ does not use the centers. This weight is near zero at one example per class, where every center is almost entirely its classifier-derived prior, largest at a few examples per class (about 0.24 at two, against 0.5 for sample means, from the blend weights in Table~\ref{tab:refcontrol}), and vanishes as the budget grows. The estimates shared by all classes, namely the global mean $\mu_G$, the prior coefficient $\alpha$, and the covariance, use the same examples at every budget.
When a branch gives the correct class strictly higher evidence than every other class on all calibration examples, its cross-entropy decreases toward zero as its scale grows, so the fitted scale has no finite optimum and is the value reached after 300 steps. This is the case for both scales of the CIFAR-10 ResNet-18 (100.00\% training accuracy). With 1,000, 3,000, and 10,000 steps, $\kappa_l$ grows from 1.66 to 2.13, 3.32, and 16.1, while the mean AUROC changes by at most 0.3 (92.5 to 92.2). On the two CIFAR-100 settings, both scales converge within 3,000 steps.

\section{Additional Results}\label{app:additional}

\begin{figure}[H]
    \centering
    \includegraphics[width=.6\linewidth]{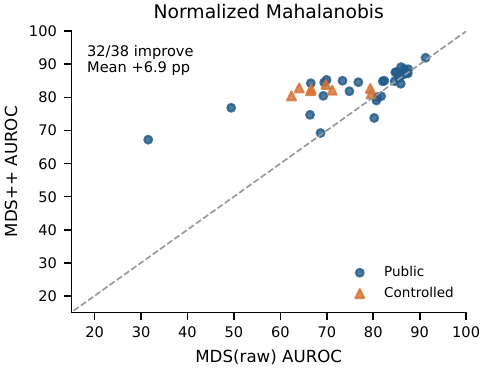}
    \caption{\textbf{Normalized class references improve feature-based detection across models.}
    Each point is a checkpoint; points above the diagonal favor the normalized-feature score.
    The comparison fits the Mahalanobis reference on raw versus normalized features.}
    \label{fig:normalization}
\end{figure}

\paragraph{Normalization Comparisons.}
Feature normalization follows Mahalanobis++~\citep{muller2025mahalanobis}.
Figure~\ref{fig:normalization} compares raw and normalized Mahalanobis references on all 38 ImageNet checkpoints.
MDS++ exceeds raw-feature Mahalanobis on 32 of the 38 checkpoints, with an average gain of 6.9 points.

\begin{table}[H]\centering\small
    \caption{Near- and far-OOD AUROC at full calibration. CIFAR averages three benchmark models, and ImageNet averages six.}
    \begin{tabular}{lrrrr}
\toprule
Score & CIFAR near & CIFAR far & IN near & IN far \\
\midrule
MSP & 80.9 & 81.0 & 76.3 & 83.4 \\
GEN & 81.8 & 83.4 & 79.7 & 87.1 \\
TRIM & 81.5 & 83.1 & 79.8 & 86.5 \\
MaxLogit & 81.6 & 83.1 & 75.5 & 82.5 \\
Energy & 81.5 & 83.3 & 73.5 & 79.8 \\
LogitGap & 82.0 & 82.7 & 78.3 & 85.7 \\
GradNorm & 58.5 & 61.3 & 47.6 & 46.4 \\
ReAct & 79.0 & 83.6 & 78.4 & 87.1 \\
DICE & 76.9 & 79.1 & 61.4 & 63.8 \\
ASH-S & 42.1 & 48.2 & 43.2 & 41.1 \\
SCALE & 43.7 & 50.6 & 62.4 & 67.2 \\
KNN & 82.0 & 85.8 & 80.4 & 86.0 \\
SHE & 73.3 & 75.7 & 78.7 & 82.0 \\
MDS (raw) & 70.1 & 78.7 & 77.7 & 83.2 \\
MDS++ & 78.5 & 86.7 & 82.7 & 87.8 \\
RMDS++ & \textbf{82.3} & 85.5 & 82.5 & 87.6 \\
fDBD & 82.0 & 84.7 & 78.7 & 86.8 \\
NCI & 81.8 & 84.9 & 79.2 & 87.9 \\
ViM & 78.3 & 85.5 & 80.4 & 86.7 \\
NNGuide & 81.5 & 84.4 & 81.8 & 87.8 \\
ActSub & 77.9 & 84.5 & 81.6 & 87.3 \\
HEAT & \underline{82.1} & \underline{86.9} & \underline{83.6} & \underline{88.4} \\
COMBOOD & 79.8 & \textbf{92.3} & 81.9 & 86.4 \\
MME & 46.1 & 53.7 & 77.9 & 84.4 \\
\textbf{\ours} & 81.9 & 86.8 & \textbf{84.1} & \textbf{89.6} \\
\bottomrule
\end{tabular}

\end{table}

\begingroup\small\setlength{\tabcolsep}{4pt}
\begin{longtable}{lrrrrrr}
\caption{Checkpoint-level AUROC, with the checkpoint groups of Table~\ref{tab:benchmark}. All models use full calibration data; ctrl rows are the eight controlled ResNet-50 models. Best baseline is the highest AUROC among the 24 baselines of Table~\ref{tab:benchmark}.}\label{tab:allmodels}\\
\toprule Model & Norm & Concentration & GEN & MDS++ & \ours & Best baseline \\
\midrule\endfirsthead
\toprule Model & Norm & Concentration & GEN & MDS++ & \ours & Best baseline \\
\midrule\endhead
\bottomrule\endfoot
\multicolumn{7}{l}{\textit{CE: torchvision V1 CNNs with one-hot cross-entropy}} \\
R50 V1 plain CE & 70.2 & 23.6 & 81.9 & 84.3 & \underline{87.3} & \textbf{91.8} \\
tv R152 V1 & 67.8 & 26.6 & 84.6 & 85.3 & \underline{88.7} & \textbf{92.3} \\
tv RX101 V1 & 60.0 & 41.4 & 84.8 & 84.5 & \underline{88.7} & \textbf{92.0} \\
tv WR101 V1 & 50.7 & 40.0 & 84.0 & 85.0 & \underline{88.4} & \textbf{90.1} \\
tv RegY16 V1 & 44.4 & 33.2 & 84.9 & 84.6 & \textbf{89.5} & \underline{89.4} \\
tv MNv2 V1 & 77.1 & 22.5 & 79.6 & 76.9 & \underline{82.1} & \textbf{88.8} \\
tv MNv3-L V1 & 76.5 & 33.7 & \underline{82.9} & 67.2 & 79.7 & \textbf{83.2} \\
\midrule
\multicolumn{7}{l}{\textit{Other: torchvision V2 CNNs and four other ResNet-50 recipes}} \\
R50 bt & 27.0 & 41.0 & 81.7 & 80.1 & \underline{85.2} & \textbf{86.3} \\
R50 gluon LS & 26.8 & 43.1 & 81.0 & 79.1 & \underline{84.7} & \textbf{85.4} \\
R50 am AugMix & 26.6 & 40.2 & 81.6 & 73.8 & \underline{83.6} & \textbf{85.7} \\
R50 ram AugMix+RA & 30.9 & 54.5 & 81.1 & 80.4 & \textbf{84.3} & \underline{84.0} \\
R50 V2 LS+mixup & 25.5 & 61.1 & 81.9 & \underline{84.1} & \textbf{85.9} & \textbf{85.9} \\
tv R152 V2 & 21.3 & 65.8 & 83.1 & \underline{87.4} & \textbf{87.8} & \underline{87.4} \\
tv RX101 V2 & 18.9 & 69.7 & 80.5 & \underline{87.3} & 86.3 & \textbf{87.5} \\
tv WR101 V2 & 20.9 & 64.5 & 82.4 & \textbf{88.5} & \underline{88.4} & \textbf{88.5} \\
tv RegY16 V2 & 18.6 & 47.7 & \underline{83.3} & \textbf{88.6} & \textbf{88.6} & \textbf{88.6} \\
tv MNv2 V2 & 44.7 & 42.7 & 77.5 & \underline{80.5} & \textbf{82.4} & \underline{80.5} \\
tv MNv3-L V2 & 41.1 & 64.4 & 79.4 & 74.7 & \underline{80.2} & \textbf{80.3} \\
\midrule
\multicolumn{7}{l}{\textit{BCE: ResNet-50 with per-class BCE}} \\
R50 a3 BCE short & 51.9 & 45.3 & \underline{80.9} & 69.2 & 76.3 & \textbf{81.0} \\
R50 a1 BCE+mixup & 51.8 & 53.2 & 83.7 & 81.9 & \underline{85.2} & \textbf{87.2} \\
R50 a1h BCE & 22.6 & 64.4 & 82.7 & \textbf{87.6} & \underline{83.3} & \textbf{87.6} \\
R50 GN a1h & 22.6 & 69.2 & 82.3 & \textbf{87.6} & \underline{83.3} & \textbf{87.6} \\
\midrule
\multicolumn{7}{l}{\textit{Trf.: transformers and ConvNeXt}} \\
ViT augreg IN-1k & 43.2 & 64.2 & 83.8 & \underline{84.9} & 84.8 & \textbf{85.5} \\
ViT SAM IN-1k & 61.8 & 38.9 & 84.0 & 85.0 & \underline{85.3} & \textbf{85.4} \\
ViT augreg2 21k & 21.9 & 70.4 & 87.0 & 89.2 & \underline{89.7} & \textbf{90.0} \\
DeiT-B & 23.3 & 47.1 & 82.6 & 84.9 & \underline{85.2} & \textbf{85.5} \\
DeiT3-B & 18.5 & 31.7 & 85.4 & 86.1 & \underline{86.5} & \textbf{86.9} \\
Swin timm in1k & 17.0 & 82.1 & 82.3 & \underline{85.9} & \textbf{86.5} & \textbf{86.5} \\
ConvNeXt IN-1k & 17.7 & 61.9 & 84.1 & 86.9 & \underline{87.1} & \textbf{87.8} \\
ConvNeXt 22k & 18.1 & 22.1 & 90.3 & 92.0 & \underline{92.4} & \textbf{92.5} \\
\midrule
\multicolumn{7}{l}{\textit{Controlled ResNet-50 models}} \\
R50 ctrl base & 70.5 & 28.4 & 82.3 & 82.9 & \underline{86.4} & \textbf{91.0} \\
R50 ctrl gelu & 66.0 & 24.2 & 82.9 & 80.5 & \underline{85.3} & \textbf{90.0} \\
R50 ctrl ln & 73.1 & 34.6 & 82.9 & 82.7 & \underline{85.0} & \textbf{85.3} \\
R50 ctrl ls & 35.8 & 38.0 & 80.1 & 81.0 & \textbf{85.1} & \underline{83.8} \\
R50 ctrl bce & 76.1 & 25.0 & 81.3 & 82.0 & \underline{83.9} & \textbf{85.7} \\
R50 ctrl mixup & 57.6 & 32.4 & 78.5 & 82.2 & \textbf{85.7} & \underline{82.9} \\
R50 ctrl wd2 & 69.6 & 34.9 & 81.6 & 82.6 & \underline{85.8} & \textbf{90.2} \\
R50 ctrl 90ep & 60.4 & 33.0 & 83.5 & 83.9 & \underline{87.7} & \textbf{91.1} \\
\end{longtable}

\endgroup

\begin{figure}[H]
    \centering
    \includegraphics[width=.55\linewidth]{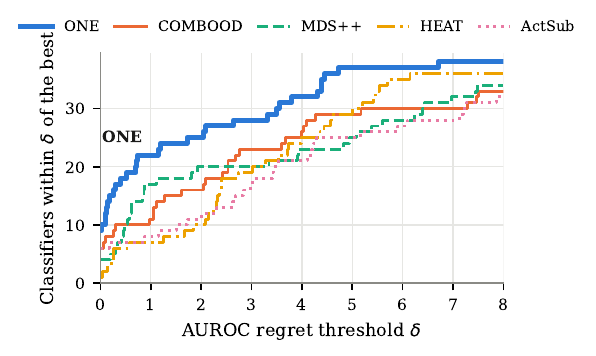}
    \caption{\textbf{Classifiers within $\delta$ AUROC of the best score.} All evaluated classifiers (nine settings, 30-checkpoint panel, three larger models), full calibration.}
    \label{fig:deltaprofile}
\end{figure}

\paragraph{Statistical Reliability.}
Table~\ref{tab:stats} compares \ours{} with seven strong baselines on every checkpoint of the nine settings, the panel, and the larger models: the mean AUROC difference with a 95\% confidence interval from a bootstrap over checkpoints (all OOD sets of a checkpoint resampled together), and the number of checkpoints and of (checkpoint, OOD set) pairs on which \ours{} is higher, tied (within 0.05), or lower. With the median over each checkpoint's OOD sets in place of the mean, \ours{} again has the highest average (87.7; next HEAT 85.8). At every balanced budget, \ours{}'s nine-setting mean exceeds the best baseline in each of the four calibration draws, with a standard deviation over draws of at most 0.13. Figure~\ref{fig:deltaprofile} counts, for each margin $\delta$, the classifiers on which a score is within $\delta$ AUROC of the best of the 25 scores; \ours{} covers the most classifiers at every margin, within 1 point of the best on 22 classifiers and within 3 points on 28. Per-OOD results are in Appendix~\ref{app:perood}.

\begin{table}[H]\centering\small\setlength{\tabcolsep}{4pt}
    \caption{\textbf{Paired AUROC comparisons of \ours{} with strong baselines.} $\Delta$AUROC is \ours{} minus the baseline; H/T/L counts higher, tied (within 0.05), and lower checkpoints or (checkpoint, OOD set) pairs. $^\dagger$Needs multi-layer features; $^\ddagger$trains energy networks.}\label{tab:stats}
    \begin{tabular}{lccc}
\toprule
 & & Checkpoints & (Checkpoint, OOD set) pairs \\
Baseline & $\Delta$AUROC [95\% CI] & H/T/L & H/T/L \\
\midrule
HEAT$^\ddagger$ & +1.74 [+1.14, +2.34] & 29/2/7 & 228/5/71 \\
COMBOOD$^\dagger$ & +1.72 [+0.86, +2.61] & 28/1/9 & 199/3/102 \\
RMDS++ & +2.01 [+1.31, +2.69] & 30/1/7 & 208/5/91 \\
MDS++ & +2.19 [+1.20, +3.27] & 30/1/7 & 208/5/91 \\
NNGuide & +3.47 [+2.67, +4.34] & 36/0/2 & 245/3/56 \\
ActSub & +5.09 [+1.97, +9.47] & 30/0/8 & 222/2/80 \\
GEN & +2.72 [+1.99, +3.36] & 36/0/2 & 235/2/67 \\
\bottomrule
\end{tabular}

\end{table}

\paragraph{Label-Free Calibration.}
\ours{} uses the calibration labels in three places: the correct-classification filter, the grouping of examples into classes, and the fit of the two scales. Replacing the labels with the classifier's predictions in all three, and fixing $\kappa_l=1$ (with predicted labels, the likelihood of $\kappa_l$ has no finite maximum), gives a variant that uses no labels (Table~\ref{tab:labelfree}). The two differ by at most 0.4 points at every budget.

\begin{table}[H]\centering\small
    \caption{\textbf{Label-free calibration.} Nine-setting mean AUROC at $k$ calibration examples per class (mean over four draws) and at full calibration.}\label{tab:labelfree}
    \begin{tabular}{lrrrrrrrr}
\toprule
Images per class & 1 & 2 & 3 & 5 & 10 & 20 & 50 & Full \\
\midrule
\ours{} & 84.6 & 85.3 & 85.7 & 86.0 & 86.3 & 86.6 & 86.7 & 86.9 \\
\ours{}, label-free & 85.0 & 85.4 & 85.8 & 86.0 & 86.2 & 86.5 & 86.7 & 86.8 \\
\bottomrule
\end{tabular}

\end{table}

\paragraph{Calibration Budgets per Setting.}
Table~\ref{tab:budgetall} lists the nine-setting mean AUROC behind Figure~\ref{fig:teaser}c at every balanced budget for every score whose result changes with the number of calibration samples; Table~\ref{tab:budgetsettings} in Section~\ref{sec:budget} shows the five strongest of them at full calibration. Scores that use only the logits (MSP, MaxLogit, Energy, GEN, TRIM, LogitGap, GradNorm) or no calibration data (ASH-S, SCALE) do not change with the budget, and NCI, fDBD, ReAct, and DICE, which use only a global mean or an activation percentile, change by at most 0.2 points; both tables include the strongest of each group, GEN and NCI, and omit the others.

\begin{table}[H]\centering\small\setlength{\tabcolsep}{3.5pt}
    \caption{Balanced per-class calibration budgets for every calibration-dependent score. Mean AUROC over the nine settings and four draws; bold marks the best score per budget. --: no within-class degrees of freedom at one sample per class; $^*$the entry averages successful draws. $^\dagger$Needs multi-layer features; $^\ddagger$trains energy networks.}\label{tab:budgetall}
    \begin{tabular}{lrrrrrrrr}
\toprule
Score & 1 & 2 & 3 & 5 & 10 & 20 & 50 & Full \\
\midrule
KNN & 55.4 & 52.2 & 49.1 & 48.1 & 47.1 & 53.4 & 79.2 & 84.2 \\
NNGuide & 77.8 & 80.5 & 81.9 & 83.5 & 84.8 & 85.2 & 85.1 & 84.9 \\
MDS (raw) & -- & 75.7 & 77.4 & 78.3 & 78.5 & 79.0 & 78.5 & 79.6 \\
MDS++ & -- & 77.6 & 81.0 & 83.3 & 84.0 & 84.7 & 84.6 & 85.5 \\
RMDS++ & -- & 71.7 & 80.8 & 79.7 & 84.9 & 85.2 & 79.1 & 85.4 \\
CTM & 79.0 & 82.6 & 83.6 & 84.7 & 85.1 & 85.6 & 85.8 & 85.9 \\
SHE & 72.4 & 75.7 & 76.7 & 77.5 & 78.0 & 78.5 & 78.7 & 78.9 \\
ViM & 69.7 & 74.6 & 76.9 & 79.3 & 80.8 & 81.8 & 83.5 & 84.1 \\
ActSub & 70.9 & 73.9 & 75.7 & 78.4 & 81.9 & 83.3 & 84.1 & 84.4 \\
HEAT$^\ddagger$ & 79.2 & 76.0 & 81.4 & 84.5 & 85.4 & 85.9 & 85.4 & 86.3 \\
MME & 66.5 & 71.3 & 72.6 & 73.1 & 73.3 & 73.4 & 71.9 & 71.9 \\
COMBOOD$^\dagger$ & 77.7$^*$ & 77.7$^*$ & 78.0$^*$ & 78.0$^*$ & 77.8 & 77.8 & 82.9 & 86.2 \\
\midrule
NCI & 84.5 & 84.4 & 84.4 & 84.5 & 84.4 & 84.4 & 84.4 & 84.4 \\
GEN & 83.9 & 83.9 & 83.9 & 83.9 & 83.9 & 83.9 & 83.9 & 83.9 \\
\midrule
\textbf{\ours} & \textbf{84.6} & \textbf{85.3} & \textbf{85.7} & \textbf{86.0} & \textbf{86.3} & \textbf{86.6} & \textbf{86.7} & \textbf{86.9} \\
\bottomrule
\end{tabular}

\end{table}

\paragraph{Classifier-Derived Centers by Branch.}
Table~\ref{tab:centerbranch} repeats the center comparison of Table~\ref{tab:refcontrol} at one image per class for each score. The classifier-derived centers raise the feature evidence $B$ alone from 77.1 to 83.4 AUROC; combined with the classifier evidence, the gain is 0.5 under scalar fusion and 1.0 under class-wise combination.

\begin{table}[H]\centering\small
    \caption{Center estimation at one image per class, by score. Mean AUROC over the nine settings and four draws, with our covariance in every row.}\label{tab:centerbranch}
    \begin{tabular}{lrr}
\toprule
Score & Sample means & Classifier priors \\
\midrule
Feature evidence $B$ & 77.1 & 83.4 \\
Scalar fusion $A+B$ & 84.1 & 84.6 \\
Class-wise (\ours) & 83.6 & 84.6 \\
\bottomrule
\end{tabular}

\end{table}

\paragraph{Larger Pretrained Models.}
We evaluate three larger models fine-tuned on ImageNet-1k: CLIP ViT-L/14 (timm \texttt{vit\_large\_patch14\_clip\_224.openai\_ft\_in1k}; 304M parameters; 87.8\% top-1), SigLIP SO400M (\texttt{vit\_so400m\_patch14\_siglip\_378.webli\_ft\_in1k}; 429M; 89.7\%), and EVA02-L (\texttt{eva02\_large\_patch14\_448.mim\_m38m\_ft\_in1k}; 305M; 89.7\%).
Images are resized to each model's input resolution (224, 378, and 448 pixels) and normalized as in its timm configuration; all 25 scores use the same features, OOD sets, and calibration protocol as the panel.
Table~\ref{tab:large} reports full-calibration AUROC and FPR95, and Table~\ref{tab:largebudget} reports the AUROC regret of \ours{} at each balanced budget.

\begin{table}[H]\centering\small\setlength{\tabcolsep}{4pt}
    \caption{\textbf{Larger pretrained models, full calibration.} AUROC and FPR95 averaged over the eight ImageNet OOD sets; bold marks the best and underline the second best of the 25 scores. $^\dagger$Needs multi-layer features; $^\ddagger$trains energy networks.}\label{tab:large}
    \begin{tabular}{lrrrrrr}
\toprule
 & \multicolumn{2}{c}{CLIP ViT-L/14} & \multicolumn{2}{c}{SigLIP SO400M} & \multicolumn{2}{c}{EVA02-L} \\
\cmidrule(lr){2-3}\cmidrule(lr){4-5}\cmidrule(lr){6-7}
Score & AUROC$\uparrow$ & FPR95$\downarrow$ & AUROC$\uparrow$ & FPR95$\downarrow$ & AUROC$\uparrow$ & FPR95$\downarrow$ \\
\midrule
MSP & 84.7 & 50.7 & 87.6 & 46.6 & 86.6 & 41.7 \\
GEN & 88.2 & 36.9 & 91.8 & 28.0 & 91.5 & 27.5 \\
TRIM & 89.9 & 39.9 & 92.9 & 30.1 & 92.4 & 29.0 \\
MaxLogit & 81.4 & 46.8 & 83.3 & 42.8 & 84.2 & 38.9 \\
Energy & 79.0 & 49.6 & 79.1 & 47.3 & 81.0 & 40.8 \\
LogitGap & 86.1 & 41.6 & 89.5 & 34.4 & 88.9 & 33.5 \\
GradNorm & 69.3 & 57.3 & 21.1 & 95.4 & 81.0 & 39.6 \\
ReAct & 79.3 & 52.0 & 89.8 & 37.8 & 78.7 & 45.3 \\
DICE & 85.3 & 58.7 & 68.8 & 83.2 & 88.6 & 45.3 \\
ASH-S & 77.0 & 77.0 & 25.6 & 93.8 & 13.4 & 99.5 \\
SCALE & 87.3 & 42.1 & 47.4 & 92.7 & 81.4 & 40.2 \\
KNN & 90.0 & 41.8 & 93.6 & \textbf{26.7} & 93.3 & 26.9 \\
SHE & 89.4 & 42.0 & 90.4 & 29.9 & 92.6 & 28.9 \\
MDS & 91.1 & 37.5 & 93.4 & 29.5 & 94.2 & 24.0 \\
MDS++ & 91.4 & 36.2 & 93.5 & 29.4 & 94.2 & 24.0 \\
RMDS++ & 91.3 & 37.1 & 93.3 & 31.1 & 93.6 & 26.7 \\
fDBD & 89.1 & 41.1 & 92.6 & 29.7 & 89.3 & 34.2 \\
NCI & 89.0 & 41.1 & 90.4 & 41.9 & 88.8 & 35.0 \\
ViM & 91.1 & 36.0 & 93.0 & 30.9 & \textbf{94.5} & \textbf{21.3} \\
NNGuide & 91.3 & 36.3 & 93.7 & 27.7 & 93.6 & 26.6 \\
ActSub & 88.8 & 47.8 & 93.1 & 29.1 & 93.0 & 28.0 \\
HEAT$^\ddagger$ & 89.7 & 35.9 & 91.0 & 33.1 & 92.1 & 27.9 \\
COMBOOD$^\dagger$ & \textbf{91.8} & \textbf{34.1} & \underline{93.8} & \underline{27.2} & \underline{94.4} & 22.9 \\
MME & 91.0 & 35.6 & 91.9 & 32.9 & \underline{94.4} & \underline{22.0} \\
\midrule
\textbf{\ours} & \underline{91.7} & \underline{34.7} & \textbf{94.0} & 27.3 & 93.9 & 25.8 \\
\bottomrule
\end{tabular}

\end{table}

\begin{table}[H]\centering\small
    \caption{\textbf{AUROC regret of \ours{} on the larger models across calibration budgets.} Regret is the gap to the best of the 25 scores at each balanced per-class budget (mean over four draws) and at full calibration; 1st marks \ours{} as the best score.}\label{tab:largebudget}
    \begin{tabular}{lrrrrrrrr}
\toprule
Images per class & 1 & 2 & 3 & 5 & 10 & 20 & 50 & Full \\
\midrule
CLIP ViT-L/14 & 2.1 & 0.7 & 0.3 & 0.4 & 1st & 1st & 1st & 0.1 \\
SigLIP SO400M & 0.5 & 1st & 1st & 1st & 1st & 1st & 1st & 1st \\
EVA02-L & 2.5 & 1.0 & 1.0 & 0.8 & 0.7 & 0.6 & 0.6 & 0.5 \\
\bottomrule
\end{tabular}

\end{table}

\subsection{Branch Evidence per OOD Set and Checkpoint}\label{app:combination}

\begin{figure}[H]
    \centering
    \includegraphics[width=0.85\linewidth]{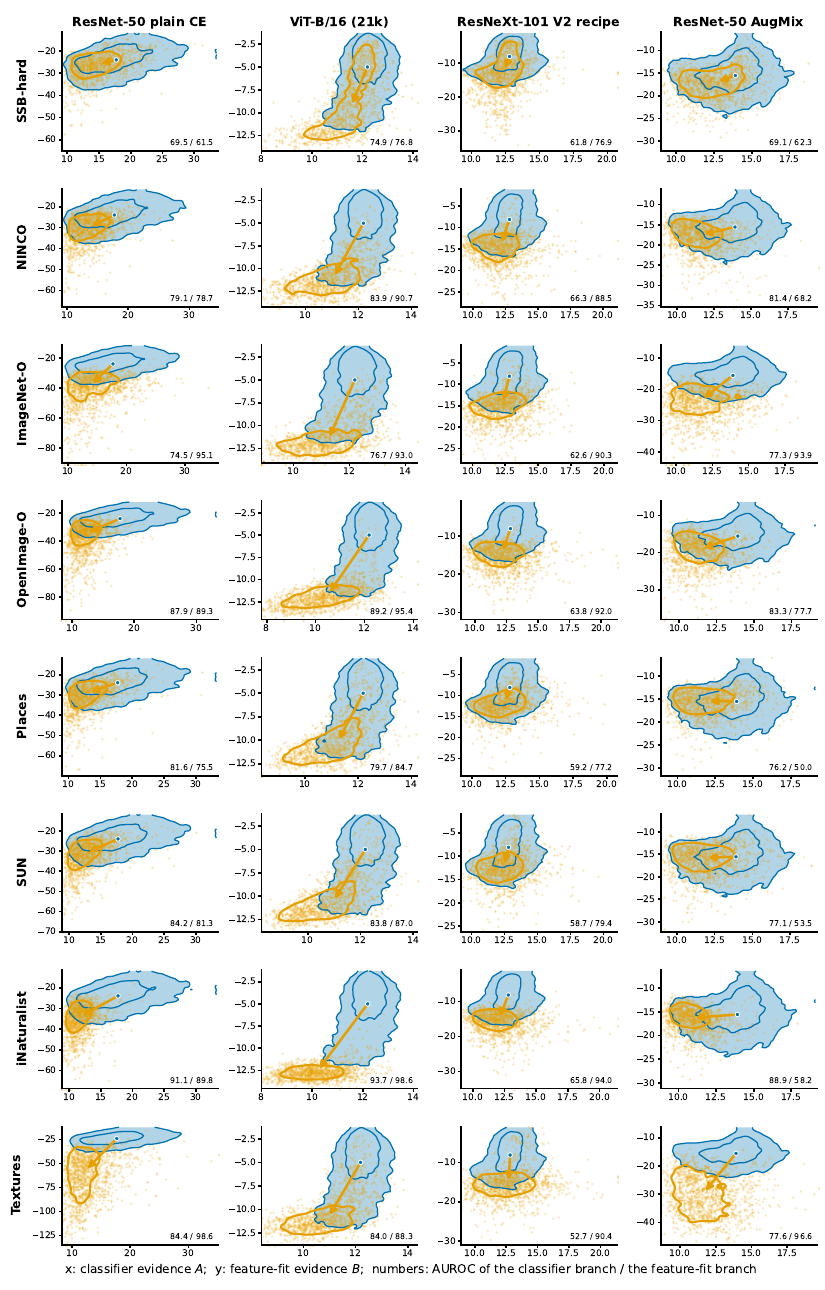}
    \caption{Classifier evidence $A$ (x) against feature-fit evidence $B$ (y) for each OOD set (rows) and checkpoint (columns), full ImageNet-train calibration. Blue: ID density (50\% and 90\%); points and contour: the OOD set and its 50\% region; arrow: from the ID median to the set's median; numbers: AUROC of the classifier branch / the feature-fit branch on that set.}
    \label{fig:combination_all}
\end{figure}

\begin{figure}[H]
    \centering
    \includegraphics[width=\linewidth]{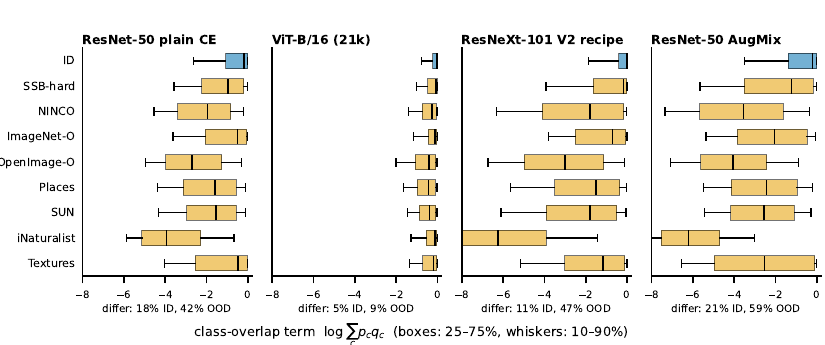}
    \caption{The class-overlap term $\log\sum_c p_cq_c$ of Equation~\eqref{eq:overlap} per OOD set on four checkpoints, on the inputs that scalar fusion $A+B$ accepts at a 95\% true-positive rate (boxes 25--75\%, whiskers 10--90\%). Below each panel: share of these inputs whose two top classes, from the classifier and from feature fit, differ.}
    \label{fig:combination_overlap}
\end{figure}

Figure~\ref{fig:combination_all} repeats Figure~\ref{fig:supportfit}a for all eight OOD sets on four checkpoints: ResNet-50 plain CE, ViT-B/16 (ImageNet-21k pretraining), the ResNeXt-101 V2 recipe, and ResNet-50 AugMix.
Where an OOD set leaves the ID cloud changes with the checkpoint and with the set, and the branch with the higher AUROC changes accordingly.
Figure~\ref{fig:combination_overlap} repeats Figure~\ref{fig:supportfit}b on the same four checkpoints: among the inputs that scalar fusion accepts, the class-overlap term stays near zero on ID and is lower on every OOD set, and on each checkpoint the two branches favor different top classes for a larger share of the accepted OOD inputs than of the accepted ID inputs, which is the mismatch the overlap term penalizes.
Adding only an agreement bit to scalar fusion, $A+B+\log 2\cdot\mathbf{1}[\hat y_a=\hat y_b]$ with the weight of MME, changes mean AUROC by $+0.08$, $-0.15$, $+0.34$, and $+0.91$ on the four checkpoints, against $+0.31$, $-0.58$, $+1.25$, and $+4.70$ for class-wise combination.

\section{Per-OOD Benchmark Results}\label{app:perood}
\begingroup\small
\begin{longtable}{lrrrrr}
\caption{Per-OOD results at full calibration. Each entry is AUROC / FPR95.}\label{tab:perood}\\
\toprule OOD dataset & GEN & RMDS++ & MDS++ & ActSub & \ours \\
\midrule\endfirsthead
\multicolumn{6}{l}{\textit{Table \thetable\ continued}}\\
\toprule OOD dataset & GEN & RMDS++ & MDS++ & ActSub & \ours \\
\midrule\endhead
\bottomrule\endfoot
\multicolumn{6}{l}{\textbf{CIFAR-10 / ResNet-18}}\\*
cifar100 & 87.3 / \textbf{51.6} & \textbf{88.4} / 55.6 & 86.4 / 59.8 & 83.8 / 61.6 & \underline{87.7} / \underline{54.0} \\*
tiny\_imagenet & \underline{86.9} / \textbf{51.2} & \textbf{87.7} / 56.2 & 85.3 / 61.7 & 83.3 / 60.7 & \underline{86.9} / \underline{55.4} \\*
svhn & 94.2 / 30.8 & 95.2 / 31.4 & \textbf{96.5} / \textbf{20.7} & 90.5 / 53.1 & \underline{96.2} / \underline{21.9} \\*
places365 & \underline{88.9} / \textbf{45.5} & \textbf{89.3} / 49.1 & 86.9 / 57.7 & 88.5 / \underline{45.6} & 88.8 / 49.8 \\*
lsun & 93.6 / \underline{35.3} & \underline{94.0} / 38.5 & 93.6 / 38.4 & 90.1 / 49.0 & \textbf{94.4} / \textbf{33.6} \\*
isun & 92.9 / \underline{38.0} & \underline{93.7} / 40.6 & 93.5 / \underline{38.0} & 88.6 / 53.9 & \textbf{94.2} / \textbf{34.4} \\*
textures & 89.7 / 44.1 & 93.6 / 38.9 & \textbf{94.0} / \textbf{31.4} & 86.8 / 56.5 & \underline{93.9} / \underline{32.2} \\*
mnist & 96.1 / 22.3 & 95.1 / 34.9 & \textbf{98.0} / \textbf{11.7} & 81.9 / 72.1 & \underline{97.8} / \underline{13.4} \\\midrule
\multicolumn{6}{l}{\textbf{CIFAR-100 / ResNet-18}}\\*
cifar10 & \textbf{79.2} / \textbf{79.6} & \underline{78.4} / \underline{81.6} & 71.6 / 86.7 & 77.0 / 84.4 & 78.0 / 82.7 \\*
tiny\_imagenet & \underline{80.2} / \textbf{74.8} & \textbf{80.4} / \underline{77.5} & 74.5 / 85.5 & 79.9 / 79.7 & 80.0 / 80.2 \\*
svhn & 83.5 / 76.5 & 87.0 / 58.6 & 89.8 / 51.4 & \textbf{92.5} / \textbf{36.6} & \underline{90.1} / \underline{49.4} \\*
places365 & 77.4 / 80.3 & \textbf{81.0} / \textbf{69.8} & 75.1 / 81.2 & \underline{79.9} / 77.5 & 78.9 / \underline{77.0} \\*
lsun & 85.4 / 66.2 & 84.0 / 71.7 & 86.2 / 62.7 & \underline{88.4} / \underline{57.5} & \textbf{89.0} / \textbf{56.6} \\*
isun & 84.4 / 68.9 & 84.0 / 70.8 & 86.3 / 60.1 & \underline{88.6} / \textbf{55.5} & \textbf{88.9} / \underline{56.5} \\*
textures & 79.5 / 77.5 & 84.0 / 65.6 & 87.2 / \textbf{53.6} & \underline{87.6} / \underline{54.0} & \textbf{87.8} / 55.6 \\*
mnist & 73.0 / 88.6 & 70.3 / 91.3 & \underline{78.4} / 85.9 & \textbf{79.2} / \textbf{72.4} & 77.4 / \underline{84.5} \\\midrule
\multicolumn{6}{l}{\textbf{CIFAR-100 / WRN-40-2}}\\*
cifar10 & \underline{78.9} / \textbf{78.4} & 78.0 / 82.5 & 75.9 / 83.7 & 71.3 / 86.7 & \textbf{79.2} / \underline{79.5} \\*
tiny\_imagenet & 78.0 / \underline{77.1} & \textbf{80.7} / 77.2 & 77.4 / 81.2 & 71.9 / 83.0 & \underline{79.3} / \textbf{76.1} \\*
svhn & 79.2 / 83.9 & \underline{89.0} / \underline{56.9} & \textbf{89.5} / \textbf{54.7} & 80.9 / 75.3 & 85.3 / 70.9 \\*
places365 & 76.0 / 80.9 & \textbf{79.6} / \textbf{75.3} & 74.9 / 81.9 & 76.8 / 80.8 & \underline{77.2} / \underline{79.1} \\*
lsun & 79.1 / 81.2 & \textbf{86.2} / \textbf{66.3} & 80.9 / 81.5 & 74.7 / 87.6 & \underline{81.2} / \underline{78.5} \\*
isun & 75.2 / 85.9 & \textbf{84.2} / \textbf{68.6} & \underline{79.8} / \underline{80.0} & 75.8 / 84.8 & 78.4 / 81.9 \\*
textures & 76.4 / 82.7 & 83.3 / 68.1 & \textbf{90.4} / \underline{44.1} & \underline{89.4} / \textbf{43.1} & 85.6 / 62.0 \\*
mnist & 76.1 / 80.3 & 65.1 / 91.4 & \underline{79.2} / \textbf{75.1} & \textbf{81.4} / \underline{76.4} & 77.9 / 77.7 \\\midrule
\multicolumn{6}{l}{\textbf{ImageNet / ResNet-50}}\\*
ssb\_hard & 69.2 / 88.4 & \underline{70.1} / \underline{81.0} & 61.5 / 90.2 & \textbf{76.0} / \textbf{77.2} & 67.8 / 87.0 \\*
ninco & 81.2 / 77.1 & 83.2 / 69.8 & 79.7 / 75.5 & \textbf{86.9} / \textbf{58.3} & \underline{83.7} / \underline{67.1} \\*
imagenet\_o & 77.2 / 76.2 & 82.0 / 63.2 & \textbf{95.1} / \textbf{29.6} & \underline{93.8} / \underline{32.8} & 92.8 / 33.9 \\*
places & 81.1 / 74.0 & 76.6 / 79.3 & 76.2 / 78.9 & \textbf{93.1} / \textbf{32.2} & \underline{81.9} / \underline{68.3} \\*
sun & 83.0 / 72.0 & 77.8 / 79.3 & 81.8 / 69.3 & \textbf{95.8} / \textbf{20.4} & \underline{86.1} / \underline{58.0} \\*
inaturalist & 92.3 / 44.6 & 91.9 / 43.0 & 91.2 / 48.4 & \textbf{98.7} / \textbf{5.7} & \underline{94.9} / \underline{29.4} \\*
textures & 83.2 / 65.9 & 89.2 / 34.6 & \textbf{98.7} / \textbf{6.3} & 96.8 / 15.0 & \underline{98.2} / \underline{7.5} \\*
openimage\_o & 87.9 / 65.1 & 88.9 / 52.8 & 90.1 / 48.0 & \underline{93.0} / \textbf{33.5} & \textbf{93.2} / \underline{36.4} \\\midrule
\multicolumn{6}{l}{\textbf{ImageNet / ViT-B}}\\*
ssb\_hard & 74.0 / 75.2 & 75.8 / \underline{68.1} & \underline{76.3} / \textbf{68.0} & 72.4 / 83.0 & \textbf{77.5} / 68.2 \\*
ninco & 87.5 / 53.5 & \underline{90.8} / \textbf{44.0} & 90.5 / 46.9 & 87.1 / 64.4 & \textbf{91.0} / \underline{45.2} \\*
imagenet\_o & 85.6 / 52.7 & 90.2 / 46.5 & \textbf{92.4} / \textbf{39.0} & 89.6 / 51.6 & \underline{91.7} / \underline{41.8} \\*
places & 84.9 / \textbf{53.9} & 85.0 / 63.5 & 84.9 / 63.0 & \textbf{86.9} / 60.6 & \underline{86.0} / \underline{56.4} \\*
sun & 87.5 / \textbf{47.5} & 86.8 / 58.8 & 87.2 / 58.1 & \textbf{88.5} / 56.5 & \underline{88.4} / \underline{50.3} \\*
inaturalist & 96.6 / 15.4 & \underline{98.3} / \underline{7.8} & \textbf{98.4} / \textbf{6.9} & 95.7 / 26.1 & \textbf{98.4} / 8.0 \\*
textures & 86.6 / 46.9 & 86.8 / 52.7 & 88.2 / 49.9 & \underline{88.4} / \underline{46.5} & \textbf{89.1} / \textbf{44.5} \\*
openimage\_o & 93.3 / 30.1 & 95.2 / 26.5 & \underline{95.3} / \underline{26.1} & 93.2 / 39.9 & \textbf{95.7} / \textbf{24.3} \\\midrule
\multicolumn{6}{l}{\textbf{ImageNet / Swin-B}}\\*
ssb\_hard & 78.3 / 68.0 & 77.7 / 64.6 & \underline{80.0} / \underline{62.0} & 77.0 / 74.4 & \textbf{81.6} / \textbf{59.8} \\*
ninco & 89.0 / 45.6 & \underline{91.6} / 41.6 & \underline{91.6} / \underline{41.1} & 87.5 / 62.5 & \textbf{92.4} / \textbf{36.5} \\*
imagenet\_o & 87.5 / 46.0 & 90.9 / 48.3 & \underline{93.5} / 36.2 & 93.0 / \underline{35.6} & \textbf{93.8} / \textbf{33.5} \\*
places & \textbf{84.9} / \textbf{55.0} & \underline{83.8} / 71.6 & 82.4 / 75.4 & 81.2 / 84.4 & \textbf{84.9} / \underline{60.9} \\*
sun & \underline{87.1} / \textbf{49.0} & 85.5 / 68.9 & 85.2 / 69.1 & 82.4 / 83.8 & \textbf{87.6} / \underline{54.8} \\*
inaturalist & 97.3 / 11.3 & 98.2 / 7.6 & \underline{98.9} / \underline{4.5} & 95.7 / 28.3 & \textbf{99.3} / \textbf{3.2} \\*
textures & 87.8 / 43.4 & 88.3 / 48.0 & \underline{91.0} / \underline{34.7} & 90.0 / 36.8 & \textbf{91.3} / \textbf{33.6} \\*
openimage\_o & 94.6 / 22.5 & 95.5 / 25.5 & \underline{96.6} / \underline{19.8} & 93.9 / 37.4 & \textbf{97.2} / \textbf{15.5} \\\midrule
\multicolumn{6}{l}{\textbf{ImageNet / ConvNeXt-B}}\\*
ssb\_hard & 69.7 / 82.7 & \textbf{75.5} / \textbf{68.5} & 75.1 / \underline{69.4} & 70.5 / 85.5 & \underline{75.3} / 70.3 \\*
ninco & 84.8 / 61.9 & \underline{88.6} / \textbf{50.9} & 88.5 / 51.5 & 85.3 / 65.8 & \textbf{88.8} / \underline{51.3} \\*
imagenet\_o & 82.7 / 56.5 & 87.0 / 58.0 & \underline{88.2} / 55.4 & \textbf{88.7} / \textbf{53.1} & 87.7 / \underline{55.1} \\*
places & 82.4 / \textbf{62.5} & \underline{83.2} / 73.1 & 82.5 / 71.8 & \textbf{83.4} / 72.3 & 82.7 / \underline{67.5} \\*
sun & \underline{84.3} / \textbf{58.1} & 84.0 / 72.7 & 83.8 / 70.4 & \textbf{84.7} / 70.8 & \underline{84.3} / \underline{65.1} \\*
inaturalist & 94.1 / 28.9 & 95.9 / \underline{18.5} & \underline{96.1} / \textbf{17.9} & 93.4 / 38.3 & \textbf{96.2} / 19.7 \\*
textures & 85.6 / 50.4 & 86.7 / 57.6 & 88.2 / 52.3 & \textbf{88.7} / \textbf{49.5} & \underline{88.6} / \underline{49.9} \\*
openimage\_o & 89.5 / 45.1 & \underline{92.7} / 38.8 & \textbf{93.2} / \underline{36.9} & 91.9 / 46.0 & \textbf{93.2} / \textbf{36.4} \\\midrule
\multicolumn{6}{l}{\textbf{ImageNet / DeiT-B}}\\*
ssb\_hard & 67.5 / 86.4 & \textbf{73.5} / \textbf{73.7} & \underline{72.7} / \underline{75.9} & 67.6 / 92.0 & 72.6 / 78.5 \\*
ninco & 81.9 / 70.5 & \textbf{87.2} / \textbf{58.1} & 86.2 / \underline{63.1} & 81.2 / 83.9 & \underline{86.3} / 63.2 \\*
imagenet\_o & 81.8 / \textbf{64.9} & 84.9 / 72.5 & \underline{85.9} / 70.2 & 85.1 / 70.2 & \textbf{86.0} / \underline{65.0} \\*
places & \underline{81.1} / \textbf{68.0} & \textbf{81.6} / 75.2 & 79.6 / 79.2 & 77.2 / 89.2 & 80.9 / \underline{71.9} \\*
sun & \textbf{82.6} / \textbf{65.7} & \underline{82.4} / 76.5 & 80.9 / 81.3 & 78.3 / 92.0 & 82.2 / \underline{71.4} \\*
inaturalist & 92.3 / 41.4 & \textbf{96.7} / \textbf{16.3} & \underline{95.9} / \underline{21.7} & 87.9 / 85.4 & 95.4 / 26.0 \\*
textures & 84.9 / \textbf{57.8} & 85.4 / 62.6 & \underline{86.0} / 62.7 & 84.8 / 66.3 & \textbf{86.4} / \underline{59.1} \\*
openimage\_o & 88.5 / 54.3 & \textbf{92.2} / \textbf{44.6} & 91.7 / 49.6 & 87.4 / 74.5 & \underline{91.9} / \underline{46.5} \\\midrule
\multicolumn{6}{l}{\textbf{ImageNet / EfficientNet-B0}}\\*
ssb\_hard & \underline{70.8} / 86.8 & 69.7 / \textbf{79.6} & 64.7 / 88.8 & 64.5 / 90.3 & \textbf{71.7} / \underline{80.0} \\*
ninco & 81.9 / 72.4 & \underline{83.2} / \underline{69.0} & 76.8 / 79.3 & 74.6 / 83.4 & \textbf{84.1} / \textbf{64.9} \\*
imagenet\_o & 84.1 / 62.7 & 83.6 / 68.9 & \textbf{90.0} / \underline{50.5} & 87.3 / 55.4 & \underline{89.9} / \textbf{44.0} \\*
places & \textbf{78.7} / \textbf{72.4} & 76.1 / 78.2 & 68.2 / 86.7 & 65.2 / 90.3 & \underline{76.3} / \underline{75.8} \\*
sun & \textbf{79.8} / \underline{71.6} & 77.1 / 77.9 & 73.9 / 79.1 & 71.2 / 85.1 & \underline{79.6} / \textbf{69.2} \\*
inaturalist & 90.6 / 48.1 & \underline{93.5} / \underline{31.6} & 88.6 / 52.2 & 81.0 / 75.9 & \textbf{94.2} / \textbf{28.3} \\*
textures & 83.7 / 62.4 & 85.6 / 53.1 & \textbf{94.4} / \textbf{23.1} & 90.4 / 38.2 & \underline{93.4} / \underline{26.8} \\*
openimage\_o & 87.0 / 62.5 & \underline{88.0} / \underline{56.3} & 83.6 / 61.6 & 79.1 / 73.1 & \textbf{89.5} / \textbf{47.9} \\\midrule
\end{longtable}
\endgroup

\end{document}